\documentclass{article}
\usepackage{microtype,graphicx,booktabs,array,xurl}
\usepackage[hyperfootnotes=false]{hyperref}

\usepackage[preprint]{icml2027}
\usepackage{amsmath,amssymb,mathtools,amsthm}
\theoremstyle{plain}
\newtheorem{theorem}{Theorem}
\newtheorem{lemma}{Lemma}

\theoremstyle{definition}

\theoremstyle{remark}

\newcommand{\R}{\mathbb{R}}
\newcommand{\E}{\mathbb{E}}
\newcommand{\Sph}{\mathbb{S}}
\newcommand{\gap}{2\lceil n/2\rceil}
\newcommand{\Kmat}{\mathcal{J}}
\newcommand{\wf}{D_{+}}
\newcommand{\ws}{D_{-}}
\newcommand{\nuf}{\nu_{+}}
\newcommand{\nus}{\nu_{-}}
\newcommand{\sgn}{\operatorname{sign}}
\newcommand{\diag}{\operatorname{diag}}
\newcommand{\hstar}{h_*}
\newcommand{\spr}{\operatorname{spr}}
\hypersetup{pdftitle={Matching Subsequence Counts Does Not Determine Whether a Network Learns},pdfauthor={Jiaxuan Guo, Jingxin Yang, Youran Sun, Fritz B. Prinz},pdfsubject={}}

\icmltitlerunning{Matching Subsequence Counts Does Not Determine Whether a Network Learns}
\begin{document}
\twocolumn[
\icmltitle{Matching Subsequence Counts Does Not Determine Whether a Network Learns}
\begin{icmlauthorlist}
\icmlauthor{Jiaxuan Guo}{stanford}
\icmlauthor{Jingxin Yang}{stanford}
\icmlauthor{Youran Sun}{umd}
\icmlauthor{Fritz B. Prinz}{stanford}
\end{icmlauthorlist}
\icmlaffiliation{stanford}{Stanford University}
\icmlaffiliation{umd}{University of Maryland, College Park}
\icmlcorrespondingauthor{Jiaxuan Guo}{guojx@stanford.edu}
\icmlkeywords{training order, feature learning, gradient flow, data mixtures}
\vskip 0.3in
]
\printAffiliationsAndNotice{}

\begin{abstract}
When a model trains on several data sources, an order with lower prediction risk (expected squared error) at a checkpoint can lose its lead later. Once two runs switch to the same data mixture and continue forever, how much of their earlier order determines the limiting risk? We count all subsequences of source labels up to a fixed length, adjacent or not. We prove that for any such length the counts can agree while the limiting risks differ. Two Gaussian sources and one hidden unit suffice, and the result extends to any fixed width. Both runs follow periodic orders under population gradient flow, starting from the same arbitrarily small weights. Small weights grow or shrink exponentially, at a rate that depends on the order. The rates of the two orders differ by at most a constant times a power of the time per visit to a source. The exponent is the matched length rounded up to an even integer, and our examples attain it. We set weight decay so that small weights grow under the faster order but shrink under the slower order and on the mixture. After any sufficiently late switch to the mixture, the slower run's weights tend to zero. The faster run keeps its risk below that of always predicting zero by at least a fixed amount. In an explicit example we guarantee both outcomes for 70\% of initial directions. With another target function the growth rates stay the same, yet both runs end up predicting zero, so the lead is lost.\looseness=-1
\end{abstract}

\section{Introduction}\label{sec:intro}

A data mixture specifies how often to train on each source. A small proxy model can help choose these proportions \citep{xie}. That leaves the order open. In bilingual pretraining, changing when each language appears can shift the losses on both languages at a fixed token budget per language \citep{rukhovich}.

Consider two explanations for a checkpoint advantage. Both runs may be approaching the same solution at different speeds. Or they may have entered different \emph{basins of attraction}, regions from which training converges to different solutions \citep{bengio}. We ask whether the risk difference survives a \emph{common continuation}. From the checkpoint onward both runs follow the same training rule on the same mixture.

How much of the earlier order do we need to predict the limiting risk? Beyond the number of visits to each source, we can count how often one source precedes another. These \emph{pair counts} determine the first correction for order in a sequence of short updates. We go further and count every subsequence of source labels up to a prescribed length, allowing gaps.

\textbf{No fixed length suffices.} For every such length we construct two periodic orders on the same prediction task. The counts agree over any whole number of periods. Join the ends of each period and group identical labels into maximal stretches. Even the lengths of these circular stretches agree, with multiplicity, for each source.

Yet after every sufficiently late switch to the mixture, the weights return to zero for one order. With the other order the network \emph{learns}. Its weights converge and its limiting risk stays below that of the zero predictor by at least a fixed amount.

The starting point matters. Near a boundary between basins, a small displacement can put two runs on opposite sides. Our runs instead start arbitrarily close to a point that is stationary for \emph{every} source. Under the mixture alone, the same initial weights would return to zero. The order must amplify a vanishing perturbation enough to leave the basin. On an open set of initial directions the risk improvement stays bounded away from zero as the initial weights shrink.

The proof separates two questions.
\begin{itemize}
\item \textbf{How much can growth differ?} At each prescribed length we bound the difference in growth rates near zero without weight decay. Even with equal pair counts, the difference can be quadratic in the time per visit. Our examples attain the power of the visit duration in this bound.
\item \textbf{When does the difference last?} We show when faster growth leads to a lasting reduction in risk and how long this takes. A different target preserves each source's linearized dynamics yet sends both runs back to zero.
\end{itemize}
\section{Related work}\label{sec:related}

\paragraph{Persistence after a switch.}
In curriculum learning, the measured advantage of ordering examples by difficulty can depend on the training budget \citep{wu}. \citet{saglietti} carry the preceding solution into the final objective by centering a quadratic penalty on it. Here the penalty stays centered at zero. Earlier training affects the continuation only through the weights at the switch.

\paragraph{Which change persists?}
The timing of a temporary visual impairment can affect accuracy after training on clean images resumes \citep{achille}. In deep linear networks, a temporary impairment can change which pathway learns a feature even when the total input--output map agrees \citep{kleinman}. A difference in risk on a common distribution rules out a change confined to the internal representation.

\paragraph{Information in pairs.}
The displacement from exchanging two short gradient flows depends on how each field varies along the other \citep{rukhovich}. \citet{pion} take two gradient steps in both orders from the same checkpoint and measure the normalized distance between the endpoints. Local estimates of the change in target loss can score permutations of sources \citep{sweeney}. For permutations of distinct updates, ordered triples can already improve on additive pair scores in a short-step expansion of terminal loss \citep{kelbel}.

Repeated labels let us hold the entire table of pair counts fixed while changing the order. In the sequence of source labels used for training, let $i_a$ be the label at position $a$. Let $N_{ij}$ count pairs of positions $a<b$ with $i_a=i$ and $i_b=j$. For any fixed scores $s_{ij}$,
\[
 \sum_{a<b}s_{i_a i_b}=\sum_{i,j}N_{ij}s_{ij}.
\]
Equal pair counts force every such score to tie. Scores recomputed along the trajectory can use information beyond the table.
\section{A common continuation for matched orders}\label{sec:setup}

\paragraph{Training and evaluation.}
Each source supplies an input $X$ and the same target function, the \emph{teacher} $f_*(X)$. We train a predictor, the \emph{student} $f_\theta(X)$. The source risk and mixture risk are
\[
 R^{(i)}(\theta)=\tfrac12\E_i[(f_\theta(X)-f_*(X))^2],
 \quad R=\sum_i\pi_i R^{(i)},
\]
where $\pi_i$ is the fraction of training time on source $i$ in a period. Our baseline is the risk $R(0)$ of the zero predictor. We measure risk improvement by $\Delta R=R(0)-R(\theta)$.

A word $D=i_1\cdots i_L$ specifies one period of the training order. Reading from left to right, each letter selects a source for a visit of duration $h$, so the period is $P=Lh$. During the ordered phase each run repeats its word. Both start at $\theta(0)=\varepsilon\xi$, $\|\xi\|=1$, and switch at the same finite time $T$. With source field $F_i^0=-\nabla R^{(i)}$ and weight decay $\lambda\ge0$ throughout, population gradient flow gives
\[
 \dot\theta=\begin{cases}
 F_i^0(\theta)-\lambda\theta & \text{on a visit to }i,\ t<T,\\
 -\nabla V_\lambda(\theta)& t\ge T .
 \end{cases}
\]
The undamped mixture field is $\bar F^0=\sum_i\pi_i F_i^0=-\nabla R$. The continuation field $\bar F^\lambda=\bar F^0-\lambda\theta$ is the negative gradient of the penalized loss $V_\lambda=R+\lambda\|\theta\|^2/2$. We evaluate both runs without the penalty.

\paragraph{Matching.}
For a string $u=u_1\cdots u_\ell$, its subsequence count $N_u(D)$ is the number of choices of positions $j_1<\cdots<j_\ell$ with $i_{j_k}=u_k$ for each $k$. The positions may have gaps. For instance, in $0110$ the first zero precedes both ones, so $N_{01}=2$. Equality of all counts through length $n$ is called $n$-binomial equivalence \citep{lejeune}. The \emph{matching depth} $n$ specifies how much agreement we require. The words may agree further.

A circular stretch is a maximal sequence of identical letters when the ends of the word are joined. We call two orders \emph{matched} through length $n$ if their counts agree through $n$ and they have the same multiset of circular stretch lengths for each source. Consecutive periods join end to end, so these lengths give each source's uninterrupted training times in units of visits. We exclude pairs related by rotation, reversal, relabeling or a combination of these operations.

Counts use the written starting position. Splitting a subsequence where two words join gives
\[
 N_u(DE)=\sum_{u=xy}N_x(D)N_y(E),\qquad N_{\emptyset}=1 .
\]
At a whole-period switch the counts through length $n$ agree across the complete histories, including subsequences spanning periods. The risk conclusions also cover switches inside a period, where the counts can differ.

\paragraph{Two matched orders.}
The first pair in the construction of Section~\ref{sec:growth} uses two substitution blocks $A,B$ and a common suffix $Z$,
\[
 A=1000001,\quad B=1010101,\quad Z=100111111001 .
\]
We compare
\begin{equation}\label{eq:running-orders}
 D_-=ABBAZ,\qquad D_+=BAABZ .
\end{equation}

Each prefix contains $16$ zeros and $12$ ones. The suffix adds $4$ zeros and $8$ ones, giving $20$ visits to each source. Both prefixes and the suffix are palindromes, so within each piece there are as many $01$ as $10$ pairs. Only pairs crossing into the suffix contribute to the imbalance in either word,
\[
 N_{01}-N_{10}=16\cdot8-12\cdot4=80 .
\]
Thus both orders have the same pair counts, with more $01$ than $10$ pairs. The count of $001$ distinguishes the words. The common suffix breaks the rotation symmetry of the prefixes (Appendices~\ref{app:pairs} and~\ref{app:counting}).

\paragraph{The prediction task.}
The sources are centered bivariate Gaussians with unit marginal variances. The correlations are $-1/2$ on source $0$ and $1/2$ on source $1$. The student has one hidden unit with weights $\theta=(a,w)$,
\[
 f_\theta(X)=a\sigma(w^\top X),\qquad
 \sigma(t)=\int_0^t e^{-x^2/2}\,\mathrm{d}x .
\]
The \emph{original teacher} uses opposing coefficients,
\begin{equation}\label{eq:teachers}
 f_*(X)=-48\sqrt{2}\,\sigma(X_1)+26\sqrt{5}\,\sigma(2X_1).
\end{equation}
Section~\ref{sec:sign} explains how these coefficients help a student with small initial weights leave the basin of zero.

\paragraph{Growth near zero.}
Both factors in the student's prediction vanish at zero. Its derivative vanishes there too, so zero is stationary for each source. Write $J_i=\mathrm{D}F_i^0(0)$ for the source Jacobian. Let $\gamma$ be the largest eigenvalue of $\bar J=\sum_i\pi_iJ_i$, the \emph{mixture rate}, and $v$ a corresponding unit eigenvector, the \emph{leading direction}.

We apply the visit matrices to a column vector, so the first visit supplies the rightmost factor of the linear period map. Without decay this map and its growth rate are
\begin{equation}\label{eq:growth}
 G_D=e^{hJ_{i_L}}\cdots e^{hJ_{i_1}},\quad
 \nu(D)=\frac{\log\spr(G_D)}{P}.
\end{equation}
The spectral radius $\spr(G_D)$ gives the asymptotic growth factor per period. The logarithm converts it to an additive change, which we divide by elapsed time.

Weight decay multiplies the map by $e^{-\lambda P}$ and subtracts $\lambda$ from the rate. Call the orders with higher and lower rates \emph{fast} and \emph{slow}, respectively, and write $\nuf>\nus$. Define the decay interval and its width by
\begin{equation}\label{eq:decay}
 b=\max\{\gamma,\nus\},\quad b<\lambda<\nuf,\quad W=\nuf-b .
\end{equation}
Inside this interval the fast order's leading mode, the component along the dominant eigenvector, grows from period to period. The slow order and the mixture both contract small perturbations over repeated periods.

\paragraph{The comparison.}
We say that a run \emph{learns} if its weights converge after the switch and the limiting risk improves on the baseline by a positive amount independent of $\varepsilon$ and $T$. The runs \emph{separate} if the fast run learns and the slow run returns to zero.

Growth under the fast order could still stop close to zero, where the common continuation would undo it. The original teacher ensures that the fast run grows far enough to keep the improvement.

\begin{theorem}[Separation for matched orders]\label{thm:main}
Fix the sources, student and original teacher of this section. For any integer $n\ge1$ put $r=\gap$. We can first choose two words matched through length $n$ and constants $k,\delta>0$ and $0<\alpha<1$ so that the following holds. Take any sufficiently small visit duration $h>0$. Then
\[
 \gamma<\nus<\nuf,\qquad
 W=\kappa_n h^r+O(h^{r+2}),\quad \kappa_n>0 .
\]
Next choose any $\lambda$ in \eqref{eq:decay}. Finally choose $\varepsilon$ and define the net fast rate $\rho$ and sufficient switch time $t_+$ by
\begin{equation}\label{eq:initial}
 0<\varepsilon\le k\sqrt{\lambda-b},\quad
 \rho=\nuf-\lambda,\quad t_+=\frac{\log(1/\varepsilon)}{\rho}.
\end{equation}
The slow run returns to zero after every finite switch from every initial direction. For every $\xi$ in the two caps
$\mathcal U_\alpha=\{\xi:\|\xi\|=1,\ |v^\top\xi|>\alpha\}$ and every finite $T\ge t_+$, the fast run learns. Its risk improvement is at least $\delta$ from the switch onward, including at the limit.
\end{theorem}

Consider switching at $P\lceil t_+/P\rceil$ from a direction in these caps. Any deterministic prediction of limiting risk using only the matched statistics for the order must give the same answer twice. The true limits differ by at least $\delta$, so one absolute error is at least $\delta/2$ \citep{guobits}. Section~\ref{sec:growth} constructs words whose length grows with $n$ and bounds their rate difference. Section~\ref{sec:sign} shows when the fast run turns that difference into a lasting improvement.
\section{Growth beyond pair counts}\label{sec:growth}

Pair counts can change the linear period map, yet the growth rate has no linear term in $h$. To see why, compare visits $ij$ and $ji$ without decay. Expanding the second field about the starting point gives a displacement difference of $h^2$ times the \emph{Lie bracket} $\mathrm{D}F_j^0 F_i^0-\mathrm{D}F_i^0 F_j^0$, up to $O(h^3)$. Both fields vanish at zero, so the bracket vanishes there. Its derivative is the commutator $[J_j,J_i]=J_jJ_i-J_iJ_j$ (Appendix~\ref{app:pairs}).

Write $G_D=e^{P H_D}$ using the matrix logarithm near the identity. Summing over positions gives the generator for short visits,
\begin{align*}
 H_D(h)&=\bar J+hK_D+O(h^2),\\
 K_D&=\frac{1}{2L}\sum_{i<j}(N_{ij}-N_{ji})[J_j,J_i].
\end{align*}
The pair term $K_D$ from fast periodic switching \citep{monmarche} is skew-symmetric because each $J_i$ is symmetric. Thus each eigenvalue of $\bar J+hK_D$ has real part $v_K^*\bar Jv_K\le\gamma$ for its unit eigenvector $v_K$. The same cancellation occurs in short matrix rearrangements \citep{alaifari}. This rules out a linear rise in the rate, and evenness (proved after Lemma~\ref{lem:power}) rules out a linear drop. For the orders in \eqref{eq:running-orders}, keeping only $\bar J+hK_D$ gives identical matrices. It also misses the rise of \emph{both} rates above $\gamma$.

\paragraph{A calculation by hand.}
Each source enters the linearization through a single vector, the teacher moment $\beta_i$. The lowest-degree term in the prediction is $a w^\top X$, so
\begin{equation}\label{eq:linearization}
 \beta_i=\E_i[f_*X],\qquad
 J_i=\begin{pmatrix}0&\beta_i^\top\\ \beta_i&0\end{pmatrix}.
\end{equation}
Gaussian integration by parts gives $\E[X_1 f_*]=-48+52=4$. Conditioning on $X_1$ gives $\beta_0=(4,-2)^\top$ and $\beta_1=(4,2)^\top$. Hence $\gamma=4$ and $v=(1,1,0)^\top/\sqrt2$. Both sources push equally along the first input coordinate and in opposite directions along the second.

\begin{figure}[t]
\centering
\includegraphics[width=\columnwidth]{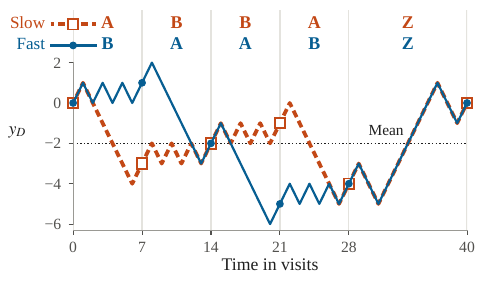}
\caption{The cumulative imbalance $y_D$ starts at zero and falls by one on each $0$ or rises by one on each $1$. Squares and circles mark the start and each block end. The curves coincide over visit counts $0$--$2$, $12$--$16$ and $26$--$40$. The dotted line marks the common time average.}
\label{fig:imbalance}
\end{figure}

Figure~\ref{fig:imbalance} adds up the opposing pushes. In units of visits the cumulative imbalance $y_D$ is the time spent on source $1$ minus that on source $0$. Write $\langle\cdot\rangle$ for the time average over a period and $\widetilde y_D=y_D-\langle y_D\rangle$ for the centered imbalance. For any balanced word, meaning one with equal source counts, this model gives
\begin{equation}\label{eq:variance}
 \nu(D)=4+8\langle \widetilde y_D^2\rangle h^2+O(h^4).
\end{equation}

Why does a variance enter? Follow the leading mode of the linear system without decay. The quantity $a^2-\|w\|^2$ is conserved and must vanish since the mode grows. Thus $e_R=w/a$ is a periodic unit vector. With primes denoting derivatives in time $t/h$ measured in visits, \eqref{eq:linearization} gives $e_R'=h(\beta_i-(\beta_i^\top e_R)e_R)$ on source $i$. Write $w_2/a=h\varphi_1+h^2\varphi_2+O(h^3)$. Equating powers of $h$ gives
\[
 \varphi_1'=2y_D',\qquad \varphi_2'=-4\varphi_1 .
\]

The first equation gives $\varphi_1=2y_D$ plus a constant. The next power of $h$ fixes that constant. Integrating the second equation over a period gives zero on the left by periodicity of $\varphi_2$. Thus $\varphi_1$ has mean zero and equals $2\widetilde y_D$ (Appendix~\ref{app:variance}). As the vector tilts, its first coordinate shortens quadratically. Since $\dot w_1=4a$, the growth rate of $w_1$ is the average of $4/(w_1/a)$. This gives the positive correction in \eqref{eq:variance}. The symmetry below removes odd powers.

Pair counts fix the signed area under the curve. Each earlier letter contributes its slope once for every later position. Equal-label pairs cancel, so the mean is $(N_{10}-N_{01})/L=-2$ for both orders. The successive $A$ blocks in the fast order make a deeper excursion.

To compute the variance from Figure~\ref{fig:imbalance}, square the height at the start of each visit and sum. The totals are $252$ and $364$ in slow and fast order. On each segment the integral of the square is the mean of the squared endpoints minus $1/6$. Since the curves close, we get
\[
 \langle \widetilde y_D^2\rangle
 =\frac{1}{40}\sum_{j=0}^{39} y_D(j)^2-\frac16-(-2)^2
 =\begin{cases}
 32/15& (D_-),\\
 74/15& (D_+).
 \end{cases}
\]

The variance difference now gives the growth-rate difference,
\[
 \nuf-\nus=8\left(\frac{74}{15}-\frac{32}{15}\right)h^2+O(h^4)
 =\frac{112}{5}h^2+O(h^4).
\]
Thus equal pair counts still allow a quadratic difference. Equal counts through length three rule it out.

\paragraph{The general bound.}
The power follows from word series \citep{bers,murua}, the parity of commutators under transposition \citep{bernier} and perturbation of a simple eigenvalue \citep{perturb}. We give a uniform bound on the rate difference with explicit constants and construct orders attaining its power.

\begin{lemma}[Power of the visit duration]\label{lem:power}
Let the $J_i$ be real symmetric with a simple largest eigenvalue of $\bar J$. For length-$L$ words with equal counts through length $n\ge1$,
\[
 |\nu(D)-\nu(\widetilde D)|\le C_n h^{\gap}
 \quad(0<h\le h_*).
\]
The constants $C_n,h_*$ in \eqref{eq:linear-scale} depend only on $n,L$, a bound on the matrix norms and the gap below the largest eigenvalue of $\bar J$. The task of Section~\ref{sec:setup} attains this power at every fixed $n$.
\end{lemma}

Write each exponential as $I+(e^{hJ_i}-I)$. Choosing the second term at a set of positions selects a subsequence. Each choice of $\ell$ positions costs at least $\ell$ powers of $h$. Matching through $n$ therefore fixes the product through degree $n$, even when some letters contribute several powers. The logarithm preserves this agreement. Dividing by $Lh$ leaves an $O(h^n)$ difference in the generators.

Transposition supplies an extra power for odd $n$. Symmetry of each matrix gives $G_D(-h)=G_D(h)^{-\top}$, hence $H_D(-h)=H_D(h)^\top$. The simple eigenvalue continuing $\gamma$ is analytic and even. For small positive $h$ it equals $\nu(D)$. Thus the first possible difference is at degree $r=\gap$.

\paragraph{Attaining the power.}
The complementary Thue--Morse words
\[
 p_0=0,\quad q_0=1,\quad p_{j+1}=p_jq_j,\quad q_{j+1}=q_jp_j
\]
match counts through length $j$ at step $j$, a result of Ochsenschl{\"a}ger reported by \citet{lejeune}. Their recursion also cancels successive terms in products of evolution operators \citep{iserles,mori}. Exact recursions for the matrix difference are known in dimension two \citep{wang,liu}.

There is an obstacle to using these words directly. The last step gives products $XY$ and $YX$, which are similar since the factors are invertible. Even after replacing the two letters by arbitrary fixed blocks, the rates agree exactly.

We replace $0,1$ in $p_r,q_r$ by $A,B$ and append the same suffix to each,
\[
 Z_r=1\,0^2\,1^{2^r+2}\,0^2\,1 .
\]
Powers repeat letters. The length is $L=8(2^r+1)$, giving \eqref{eq:running-orders} for $r=2$. Each block begins and ends with a single one. Joining the same blocks in either order therefore gives the same multiset of circular stretch lengths for each source. The unique longest stretch of ones identifies the suffix. Since $r$ is even, the two prefixes are distinct palindromes, ruling out reversal as well as rotation. The longest stretches differ in length between labels, ruling out relabeling.

Since $G_{Z_r}=I+O(h)$, appending the suffix preserves the first term in the difference, $G_{\ws}-G_{\wf}=h^{r+1}\Delta_r+O(h^{r+2})$. For even $r$, the nested commutator $\Delta_r$ has the form \eqref{eq:linearization} with a nonzero vector perpendicular to $(56,-4)^\top$, the sum of the teacher moments in $AB$. The input part of the leading eigenvector of $\bar J$ points along this sum for the prefixes and along the first axis for the balanced words. The quadratic form of $\Delta_r$ vanishes on the prefix direction but is negative on the new leading direction $v$ (Appendix~\ref{app:sharpness}). Taking the fast rate minus the slow rate reverses the sign, so $\kappa_n>0$ in Theorem~\ref{thm:main}, and evenness improves the remainder in the rate difference from $O(h^{r+1})$ to $O(h^{r+2})$. Equation~\eqref{eq:variance} puts both rates above the mixture rate.
\section{When faster growth leads to learning}\label{sec:sign}

Zero attracts both runs if we switch immediately from sufficiently small weights. Indeed, inside the decay interval the Hessian of $V_\lambda$ at zero is $\lambda I-\bar J\succ0$. The fast order must take the student out of this basin before switching can make a lasting difference.

\paragraph{A loss slice.}
The force along $v$ reveals what can oppose the attraction to zero. For odd $C^5$ source fields near zero, the cubic coefficient $c$ of the undamped mixture field along $v$ satisfies
\[
 v^\top\bar F^0(sv)=\gamma s+cs^3+O(s^5).
\]
When $\bar F^0=-\nabla R$, the relative loss $E_\lambda=V_\lambda-V_\lambda(0)$ on this line is
\[
 E_\lambda(sv)=\tfrac12(\lambda-\gamma)s^2-\tfrac14 cs^4+O(s^6).
\]
For positive $c$ and small $\lambda-\gamma>0$, the loss first rises and then falls below its value at zero. For negative $c$ the quartic term reinforces the initial rise. The trajectory can move off the line. The next result shows that the sign still decides whether the growth advantage persists.

\begin{lemma}[Sign test]\label{lem:sign}
Fix two words with the same source frequencies. Assume
\begin{itemize}
\item each $F_i^0$ is odd and $C^3$ on a ball about zero,
\item $\bar J$ is symmetric with simple largest eigenvalue $\gamma>0$ and unit eigenvector $v$,
\item visits are sufficiently short and $b=\max\{\gamma,\nus\}<\lambda<\nuf$.
\end{itemize}
Let $c=v^\top\mathrm{D}^3\bar F^0(0)[v,v,v]/6$.

If $c<0$, both runs return to zero after every finite switch from any initial state in a fixed ball about zero.

If $c>0$, suppose also that each field is globally $C^1$ and is $C^5$ with bounded first five derivatives near zero. Let $\bar F^0=-\nabla R$ for a real analytic $R$ bounded below. There exist $k,\delta>0$ and $0<\alpha<1$ depending only on the fields and words. Start at $\varepsilon\xi$ with $\|\xi\|=1$ and $0<\varepsilon\le k\sqrt{\lambda-b}$. From every initial direction the slow run returns to zero after every finite switch. For $|v^\top\xi|>\alpha$ and every finite $T\ge t_+=\log(1/\varepsilon)/(\nuf-\lambda)$, the fast run converges after the switch and $\Delta R\ge\delta$ from the switch onward, including at the limit.
\end{lemma}

The signs match the supercritical ($c<0$) and subcritical ($c>0$) scalar pitchfork normal forms \citep{Strogatz2015Nonlinear}. Appendix~\ref{app:sign} proves Lemma~\ref{lem:sign}.

\paragraph{Why the negative sign erases the difference.}
The cubic term points inward along $v$. The gap below $\gamma$ makes the linear field contract transverse directions. Together these give the local bound
\[
 \theta^\top(\bar F^0(\theta)-\lambda\theta)\le-\tfrac12|c|\|\theta\|^4 .
\]
The change in squared norm over a period is twice the left side times $P$, up to $O(P^2)$. On a fixed small annulus the negative term dominates. Thus a ball stays invariant at period ends. Within each period the run stays in a slightly larger ball from which the mixture takes it to zero (Appendix~\ref{app:negative}). Even a linearly unstable order can remain in this basin.

\paragraph{Why the slow run stays small.}
For positive $c$ the slow run still has a linear contraction margin $\lambda-\nus$ and the continuation has margin $\lambda-\gamma$. Each is at least $\lambda-b$. At radius $\varepsilon$, the nonlinear force is $O(\varepsilon^3)$. Comparing it with $(\lambda-b)\varepsilon$ explains the square root in \eqref{eq:initial}. Appendix~\ref{app:sign} makes the comparison over a full period and controls excursions between period ends.

\paragraph{Why the fast run leaves.}
The growth advantage can be much smaller than the error in a short expansion of the linear period map. We therefore keep that map exact and expand only the nonlinear part. Let $z_L,z_R$ be the leading left and right unit eigenvectors of $G_{\wf}$, oriented toward $v$. The leading coordinate $s_+=z_L^\top\theta/(z_L^\top z_R)$ approaches the projection $s=v^\top\theta$ as visits get shorter.

Fix $K$ large, then $d$ small. On the positive cap, exit occurs at the first period end with $s_+\ge d$. At period ends before exit, the cone $\|\theta-s_+z_R\|\le Kd^2s_+$ gives a positive cubic contribution to the next update of $s_+$. Choose $\alpha$ near one so that every run on the cap $v^\top\xi>\alpha$ starts inside with $s_+\ge\varepsilon/2$. In the cone before exit, the coordinate one period later satisfies
\[
 s_+'\ge e^{\rho P}s_++\tfrac12 cPs_+^3 .
\]
At the boundary, contraction reduces the transverse norm by a fixed multiple of $PKd^2s_+$. This offsets the $O(Ps_+^3)$ forcing since $s_+<d$, so each period ends in the cone through exit (Appendix~\ref{app:cone}). The linear factor alone guarantees exit by $t_+$, including rounding to a period end. For the opposite cap, reflect the trajectory up to exit.

\paragraph{Why later switches still work.}
From exit on, we keep $E_\gamma$ below a fixed negative level at period ends, so that $E_\lambda$ is negative at any later switch. The function $E_\gamma$ is independent of both $h$ and $\lambda$. At exit $d\le s_+\le 2d$. The cone opening $O(d^2)$ and the $O(P)$ tilt of $z_R$ from $v$ give $\theta=s_+v+O(d^3)$ for $P\le d^2$. The quadratic term of $E_\gamma$ vanishes along $v$, so $E_\gamma=-cs_+^4/4+O(d^6)$ lies a fixed amount below zero (Appendix~\ref{app:cone}).

We need a level where the gradient never vanishes. Since $R$ is bounded below and $\gamma>0$, $\{E_\gamma\le0\}$ is compact. Here one period moves the state by $-P\nabla E_\gamma+O(P^2)$ since $\lambda-\gamma=O(P)$. For analytic $E_\gamma$ the \L{}ojasiewicz inequality \citep{absil} gives only finitely many critical values in the compact band between the exit bound and zero (Appendix~\ref{app:capture}). We can therefore choose a negative level $E_*$ above the exit losses with no critical points. Near $E_*$ the gradient norm is bounded away from zero, so one period lowers $E_\gamma$. Farther below $E_*$ the $O(P)$ motion cannot cross it. By induction from exit, every later period ends with $E_\gamma\le E_*$.

Within a period the loss changes by $O(P)$ and replacing $\gamma$ by $\lambda$ adds $(\lambda-\gamma)\|\theta\|^2/2$. Thus $E_\lambda\le E_*/2<0$ at any switch after exit (Appendix~\ref{app:capture}). The continuation can only decrease $E_\lambda$, so $\Delta R\ge-E_\lambda$ stays positive. The \L{}ojasiewicz gradient inequality \citep{absil} gives convergence of the bounded analytic gradient flow to a single point.

\paragraph{Computing the sign.}
For the single hidden unit, write $\E=\sum_i\pi_i\E_i$, $\bar\beta=\E[f_*X]\ne0$, $e=\bar\beta/\|\bar\beta\|$ and $X_e=e^\top X$. Then $v=(1,e)/\sqrt2$. For an odd activation with unit slope and a third derivative at zero, expanding the prediction on this line gives
\begin{equation}\label{eq:moments}
 c=\frac{\sigma'''(0)}{6}\E[f_*X_e^3]-\tfrac12\E[X_e^2].
\end{equation}
Here the source risks are locally $C^6$ with locally bounded derivatives up to the sixth that can be taken under the expectation. We require $\E|f_*X_e^3|<\infty$ when $\sigma'''(0)\ne0$ and omit the first term when $\sigma'''(0)=0$.

The second term is the cost of the student's own squared prediction. In the original teacher the unit with positive weight saturates sooner. The unit with negative weight dominates in the tails, where $X_1f_*$ is negative. Replacing $X_1$ by $X_1^3$ gives these negative contributions more weight.

For the equal mixture of our two sources, $X_e=X_1$. Gaussian integration by parts gives $\E[X_1 f_*]=4$ and $\E[X_1^3 f_*]=-28/5$. Since $\sigma'''(0)=-1$, the negative moment makes the first term of \eqref{eq:moments} positive and large enough to outweigh $\E[X_1^2]/2=1/2$, giving $c=13/30$. The Gaussian expectations give analytic risks (Appendix~\ref{app:moments}). Lemmas~\ref{lem:power} and~\ref{lem:sign} now prove Theorem~\ref{thm:main}.

\begin{figure*}[t]
\centering
\includegraphics[width=\textwidth]{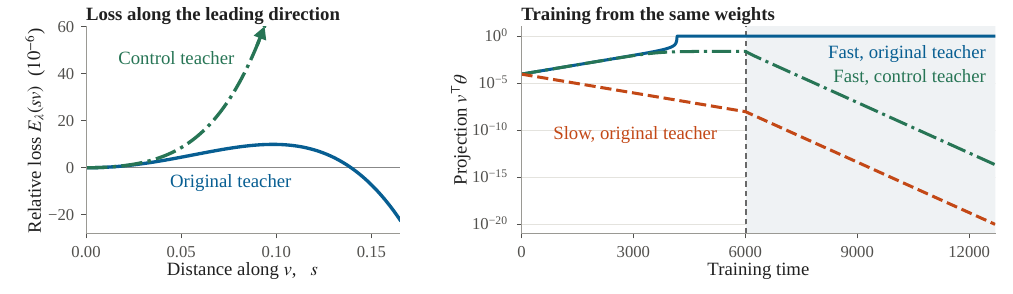}
\caption{Relative loss $E_\lambda(sv)$ for the original and control teachers (left) and the projection $s=v^\top\theta$ during training (right). The arrow shows where the control curve continues to rise beyond the top of the left panel. The vertical line marks the switch to the mixture.}
\label{fig:teachers}
\end{figure*}

\paragraph{Changing the teacher.}
Replace the target by the \emph{control teacher}
\begin{equation}\label{eq:control}
 f_{\rm ctl}(X)=4\sqrt2\,\sigma(X_1).
\end{equation}
It preserves each $\beta_i$, hence each source's linearized dynamics. For the same equal mixture, $\E[f_{\rm ctl}X_1^3]=10$ gives $c=-13/6$. The continuation on this mixture satisfies
\[
 \tfrac12\,\mathrm{d}\|\theta\|^2/\mathrm{d}t\le-(\lambda-4)\|\theta\|^2 .
\]
For $\lambda>4$ the control teacher therefore sends the student back to zero from any switch state. Figure~\ref{fig:teachers} compares the two teachers at the same initialization and decay.
\section{How long the ordered phase must last}\label{sec:cost}

\paragraph{Necessary time.}
Let $T_{\inf}$ be the infimum of switch times at which the limiting risks differ. In the positive case of Lemma~\ref{lem:sign}, fix $h,\lambda$ in the stated range. Uniformly on its caps,
\[
 T_{\inf}=t_++O_{h,\lambda}(1)\qquad(\varepsilon\downarrow0).
\]
The fast run stays within a constant times $\varepsilon e^{\rho t}$ until this quantity reaches a small fixed radius. Up to that point both runs still lie in the basin of zero. This lower bound covers every phase, and the cone estimate gives an upper bound at a period end. For equal-length words the same asymptotic estimate thus holds for switches restricted to period ends. The infimum concerns the earliest possible difference, whereas $t_+$ suffices for \emph{all} later switches.

Matching imposes a time cost. Under Lemma~\ref{lem:power}, $\rho\le W\le C_n h^r$, so the sufficient time $t_+$ is at least $\log(1/\varepsilon)/(C_n h^r)$. Since $T_{\inf}=t_++O(1)$ at fixed $h,\lambda$, dividing by $\log(1/\varepsilon)$ gives
\[
 \lim_{\varepsilon\downarrow0}\frac{T_{\inf}}{\log(1/\varepsilon)}
 =\frac1\rho\ge\frac{1}{C_n h^r}.
\]
For our orders, choosing the midpoint of the decay interval gives $\rho=W/2$ and $W\sim\kappa_n h^r$. This midpoint decay attains the time scale at each fixed depth when we take the small-initialization limit first.

The initialization bound shrinks with the decay interval, so we also let $h$ and $\varepsilon$ shrink together. For $(\lambda-b)/W$ in a compact subinterval of $(0,1)$ and $\varepsilon/\sqrt W$ sufficiently small, the uniform estimate on the caps becomes
\[
 \rho T_{\inf}=\log(\sqrt W/\varepsilon)+O(1).
\]
Both runs remain in the basin of zero while $\varepsilon e^{\rho t}$ stays below a small multiple of $\sqrt W$. Once $|s_+|$ reaches $\sqrt\rho$, cubic growth takes it to the fixed exit in $O(1/\rho)$ additional time.

\begin{table}[t]
\caption{Parameter conditions for separation when $c>0$ ($h,\varepsilon>0$), and the fast run's risk improvement from the switch onward. Lemma~\ref{lem:sign} and Theorem~\ref{thm:main} assert that $k,\alpha,\delta$ exist; the right column gives explicit bounds for the orders in \eqref{eq:running-orders}. For these orders Lemma~\ref{lem:power} applies when $h\le1/3200$.}
\label{tab:conditions}
\centering
\small
\setlength{\tabcolsep}{2pt}
\begin{tabular}{@{}lll@{}}
\toprule
 & Lemma~\ref{lem:sign}, Theorem~\ref{thm:main} & Section~\ref{sec:cost} \\
\midrule
$h$ & sufficiently small & $\le1/80$ \\
$\lambda$ & $b<\lambda<\nuf$ & $\nus<\lambda<\nuf$ \\
$\varepsilon$ & $\le k\sqrt{\lambda-b}$ & $\le\min\{10^{-4},\sqrt{(\lambda-\nus)/1300}\}$ \\
$|v^\top\xi|$ & $>\alpha$ & $>0.30$ \\
$T$ & $\ge t_+$ & $\ge t_+$ \\
\midrule
$\Delta R$ & $\ge\delta$ & $>0.003$; $>1.04$ at the limit \\
\bottomrule
\end{tabular}
\end{table}

\paragraph{A finite guarantee.}
For the orders in \eqref{eq:running-orders}, separation holds for every $0<h\le1/80$ under the explicit conditions in Table~\ref{tab:conditions}. A direct estimate shows that $\gamma<\nus<\nuf$ in this range. The slow run returns to zero for every direction and every finite switch. For every finite $T\ge t_+$, the fast run learns on the two caps $|v^\top\xi|>0.30$, which together cover $70\%$ of the sphere of initial directions. The two improvement bounds are proved in Appendices~\ref{app:finite-growth} and~\ref{app:finite-limit}.

For fixed $h,\lambda$ in this range, separation extends to almost every direction if the radius and an additive delay beyond $t_+$ may depend on direction. The exact condition is $z_L^\top\xi\ne0$ at period start. On the excluded great circle the linear growing component vanishes. For directions on that circle and any fixed delay, switching at $t_+$ plus that delay returns both runs to zero for sufficiently small $\varepsilon$ (Appendix~\ref{app:directions}).

\paragraph{A numerical check.}
For Figure~\ref{fig:teachers} take $h=1/80$, midpoint decay and $\varepsilon=10^{-4}$. Direct evaluation of the two rates gives a decay interval narrower than a thousandth of its midpoint. All three trajectories start along the fast order's leading right eigenvector $z_R$ with $v^\top z_R>0$. The first period end at or after $t_+$ is $T=6007.5$.

The two fast runs initially grow together. With the control teacher the projection levels off near zero and decays after the switch. With the original teacher the fast run retains a risk improvement of $2.486865$ at the numerical endpoint, or $3.49\%$ of baseline. The slow run ends near zero. Appendix~\ref{app:trajectories} gives the endpoint checks.

\begin{table}[t]
\caption{At fixed $P=1/80$, power $r=2$ and length $L=40$ give $h=1/3200$. Figure~\ref{fig:teachers} uses $h=1/80$ and $P=1/2$. The decay interval width $W$ is independent of $\lambda$. We estimate $t_+$ at midpoint decay with $\varepsilon=10^{-12}$.}
\label{tab:clock}
\centering
\begin{tabular}{@{}rrrr@{}}
\toprule
$r$ & $L$ & $W$ & $t_+$ (approx.) \\
\midrule
2 & 40  & $2.18731256\times10^{-6}$  & $2.52648\times10^7$ \\
4 & 136 & $1.18548344\times10^{-11}$ & $4.66156\times10^{12}$ \\
6 & 520 & $3.38207924\times10^{-18}$ & $1.63397\times10^{19}$ \\
\bottomrule
\end{tabular}
\end{table}

\paragraph{Cost at greater depths.}
In Table~\ref{tab:clock}, $\varepsilon=10^{-12}$ meets the sufficient bound in every row. The rate enclosures give the times directly, without integrating trajectories that long. Switching at the printed times also guarantees separation on the same caps (Appendix~\ref{app:short}). The cost increases steeply for this family. Both the words and $h$ change between rows, and matching depth alone cannot rank different pairs by $W$ (Appendix~\ref{app:intervals}).

\paragraph{A check with minibatches.}
We keep the original teacher, orders, $h$ and $\varepsilon$ of Figure~\ref{fig:teachers}. Each visit takes eight steps of size $\eta=h/8$ with fresh minibatches. Both phases use $\lambda$ midway between the orders' Euler stability thresholds (Appendix~\ref{app:sampling}).

We time the switches using \emph{population Euler}, which takes each step with the population gradient and weight decay. At this midpoint we linearize the fast order's population Euler period map at zero. Its log spectral radius divided by $P$ is the net Euler rate. Dividing $\log(1/\varepsilon)$ by this rate gives $t_{\rm E}$. The first period ends at or after $t_{\rm E}$ and $2t_{\rm E}$ are $5956.5$ and $11913$, respectively. At either switch we stop sampling and continue by population gradient flow.

For each of the $358$ directions in the caps, we run $8$ or $32$ paired replicates per batch size. The two runs in each pair share initial weights and Gaussian draws. For a pair to pass the numerical separation test, the slow run must end near zero. The fast run must end away from zero with a small penalized gradient, little recent movement and $\Delta R\ge1.04$. Under population Euler all $358$ directions in the caps passed at both switches.

\begin{figure}[!b]
\centering
\includegraphics[width=\columnwidth]{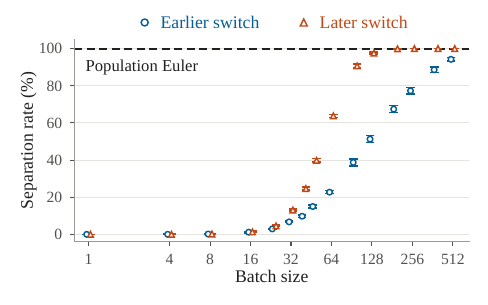}
\caption{Points show the percentage of shared-noise pairs inside the caps that pass the numerical separation test (Appendix~\ref{app:sampling}). At each batch size, the two points are offset horizontally only to avoid overlap. Bars show pointwise 95\% bootstrap intervals from resampling directions with all their replicates. The dashed line shows population Euler at both switches. In nearly all pairs that failed the test, both runs ended near zero.}
\label{fig:batch}
\end{figure}

In Figure~\ref{fig:batch} the separation rate rose with batch size, reaching $100\%$ at the later switch for $256$, $384$ and $512$. Waiting longer left the counts unchanged at the smallest batch sizes. At both switches $0/2864$ paired replicates passed at batch size $1$ and $1/2864$ at batch size $4$. At the later switch, $2860/2864$ passed at batch size $192$. Even at the largest batch size the earlier switch fell short of population Euler. In independent linear simulations with minibatch noise (Appendix~\ref{app:sampling}), the fast order's estimated growth rate near zero stayed below the net Euler rate and rose with batch size. It was negative at batch size $32$ and positive at $40$.

At batch sizes $4$, $32$, $40$, $64$, $192$ and $512$, the $95\%$ intervals for the difference in separation rates (independent Gaussian draws minus shared draws) all contained zero at both switches.
\section{Conclusion}\label{sec:discussion}

Two orders matched to any fixed length can have nearly equal growth rates and still lead to different limiting risks. Both runs start in a basin from which the common mixture would return the weights to zero. The fast order carries them out before the switch, and the slow order leaves them inside. The separation extends to any fixed student width (Appendix~\ref{app:width}). Appendix~\ref{app:random} bounds the long-run growth difference for words drawn at random each period.

Order matters in practice. In bilingual pretraining, changing when each language appears can shift the losses on both languages \citep{rukhovich}. Our results warn against two shortcuts for choosing an order. A score built from pair counts alone rates our two orders equally. A lead at a checkpoint is no guarantee either, since with another target both runs return to zero. In our model, alternating sources more often makes an order effect slower to appear. Before trusting the order that leads, continue both runs on the same mixture and see whether the lead survives.
\section*{Impact Statement}
Large language models are trained on many data sources, and a full run is too costly to repeat for every data order. It is tempting to compare orders at an early checkpoint instead. Our theory covers much simpler networks, but it shows how such a comparison can mislead. An early lead can disappear once both runs continue on the same data mixture. Even orders that share all subsequence counts up to a fixed length can end differently. Continuing both runs on the same mixture before choosing an order can help avoid spending compute on a temporary lead.

\bibliography{references}
\bibliographystyle{icml2027}
\clearpage
\appendix
\onecolumn
\counterwithin{figure}{section}
\counterwithin{table}{section}
\counterwithin{theorem}{section}
\counterwithin{lemma}{section}
\counterwithin{proposition}{section}
\counterwithin{corollary}{section}
\counterwithin{definition}{section}
\section{From subsequence counts to growth rates}
\label{app:growth}

\subsection{A uniform bound on the growth-rate difference}
\label{app:growth-bound}

The proof of Lemma~\ref{lem:power} first controls the full product. Only the passage to an eigenvalue uses the gap in the spectrum of the mixture. Suppose $\|J_i\|\le M$ in operator norm, with $M>0$, and let $g>0$ be the distance from $\gamma$ to the next eigenvalue of $\bar J$. In dimension one equal source counts give identical products and we can use any $g>0$. We will prove the bound with
\begin{equation}
 \label{eq:linear-scale}
 r=\gap,\qquad R_*=\min\left\{\frac{1}{4LM},\frac{g}{8LM^2}\right\},\qquad
 \hstar=R_*/2,\qquad C_n=\frac{4g}{3R_*^r}.
\end{equation}

To keep track of positions, introduce noncommuting variables $x_i$ and form the polynomial
\[
 \mathcal N_D=\prod_{j=1}^L(1+x_{i_j})
   =1+\sum_{\ell=1}^L\sum_{|u|=\ell}N_u(D)x_{u_1}\cdots x_{u_\ell}
\]
from left to right \citep{bers}. Each choice of positions contributes its subsequence once.
The identity $\mathcal N_{DE}=\mathcal N_D\mathcal N_E$ gives the count formula at a join in Section~\ref{sec:setup}. Thus equal coefficients through degree $n$ stay equal after any common number of complete periods. This also covers counts of subsequences crossing period boundaries.

In the linear flow the later factor acts on the left. Set $U_i(h)=e^{hJ_i}-I$. Expanding the product by the same choice of positions gives a word series \citep{murua},
\begin{equation}
 \label{eq:count-product}
 G_D(h)=I+\sum_{\ell=1}^L\sum_{|u|=\ell}N_u(D)\,U_{u_\ell}(h)\cdots U_{u_1}(h).
\end{equation}
Each factor costs at least one power of $h$. Thus the degree-$j$ coefficient is linear in counts through length $j$. Matching through $n$ gives $G_D-G_{\widetilde D}=O(h^{n+1})$. The logarithm is analytic at the identity, so $H_D-H_{\widetilde D}=O(h^n)$ after division by $Lh$.

We next isolate the eigenvalue on a disk whose radius is independent of the order. The norm of the degree-$j$ term of $G_D$ is at most $(LM|h|)^j/j!$, by multiplying the scalar exponential series that bound the individual factors. For complex $|h|\le R_*$ put $x=LM|h|\le1/4$. Then
\[
 \|G_D-I\|\le \frac{x}{1-x}\le\frac13,\qquad
 \|G_D-I-Lh\bar J\|\le\frac{x^2}{2(1-x)}\le\frac23x^2 .
\]
The logarithm series beyond its linear term has norm at most
$\|G_D-I\|^2/(2(1-\|G_D-I\|))\le4x^2/3$. Hence $H_D$ extends analytically to $H_D(0)=\bar J$ and
\[
 \|H_D-\bar J\|\le 2LM^2|h|\le g/4.
\]
On the circle $|\zeta-\gamma|=g/2$ the resolvent of the symmetric $\bar J$ has norm at most $2/g$. A Neumann series therefore gives the resolvent $(\zeta I-H_D)^{-1}$ there. Its contour integral divided by $2\pi i$ is an analytic projection of constant rank one. Taking the trace of $H_D$ times this projection gives the simple analytic eigenvalue $\Lambda_D(h)$ inside the circle \citep{perturb}. The same resolvent estimate puts the entire spectrum within $g/4$ of the spectrum of $\bar J$. For real $h$, uniqueness makes $\Lambda_D$ real, and the other eigenvalues have real parts at most $\gamma-3g/4$. Since $G_D=\exp(LhH_D)$, we have $\nu(D)=\Lambda_D(h)$ for $0<h\le R_*$.

Transposition gives the extra power for odd $n$. For symmetric $J_i$, factor by factor,
\begin{equation}
 \label{eq:transpose-growth}
 G_D(-h)^\top G_D(h)=I,\qquad H_D(-h)=H_D(h)^\top .
\end{equation}
The second identity follows by taking the logarithm near zero and continuing analytically. This is the transpose parity of the commutator expansion \citep{bernier}. The two generators have the same spectrum, so $\Lambda_D$ is even. The contour formula above is analytic in the matrix entries. Thus the $O(h^n)$ generator difference gives an $O(h^n)$ eigenvalue difference, whose first possible degree is $r$.

On $|h|=R_*$ the difference of the two branches has modulus at most $g$. Cauchy's estimate bounds the coefficient of degree $j$ by $g/R_*^j$. Summing the even degrees starting at $r$ gives
\[
 |\nu(D)-\nu(\widetilde D)|\le g\frac{(h/R_*)^r}{1-(h/R_*)^2}\le C_n h^r
 \qquad (0<h\le R_*/2).
\]
For the balanced words in our example, $M=\sqrt{20}$ and $g=4$, so $\hstar=1/(80L)$.

\subsection{The pair term at a common stationary point}
\label{app:pairs}

The pair term has zero real quadratic form. To see how it enters, write $G_{D,j}=[h^j]G_D(h)$ for the coefficient of $h^j$. In \eqref{eq:count-product}, degree two comes from one position used twice in the exponential series or two distinct positions. Subtracting the quadratic term in the logarithm gives
\begin{equation}
 \label{eq:pair-matrix}
 G_{D,2}=\frac12\sum_i N_iJ_i^2+\sum_{i,j}N_{ij}J_jJ_i,\qquad
 G_{D,2}-\frac{(L\bar J)^2}{2}
 =\frac12\sum_{i<j}(N_{ij}-N_{ji})[J_j,J_i]=L K_D .
\end{equation}
Here $N_{ii}=\binom{N_i}{2}$ and $N_{ij}+N_{ji}=N_iN_j$ for $i\ne j$. This is the pair term in periodic switching \citep{monmarche}. Since $K_D^\top=-K_D$, any complex unit vector $v_K$ satisfies
$\operatorname{Re}(v_K^*(\bar J+hK_D)v_K)=v_K^*\bar Jv_K\le\gamma$ for real $h$.

At zero, the student and all its first derivatives vanish. Its quadratic term $aw^\top X$ makes the quadratic term of $R^{(i)}$ equal to $-a\beta_i^\top w$, giving \eqref{eq:linearization}. The Gaussian moments are evaluated in Appendix~\ref{app:moments}. For two smooth source fields without decay, Taylor expansion of the second visit about the starting point gives the displacement for $ij$ minus that for $ji$ as
$h^2(\mathrm{D}F_j^0\,F_i^0-\mathrm{D}F_i^0\,F_j^0)+O(h^3)$. The bracket in parentheses vanishes at zero. Differentiating there eliminates the terms containing $F_i^0(0)$ or $F_j^0(0)$ and leaves $[J_j,J_i]$.

The two words in \eqref{eq:running-orders} have the same pair term. The prefixes $ABBA$ and $BAAB$ have $16$ zeros and $12$ ones, and $Z$ has $4$ zeros and $8$ ones. Reversal preserves each piece, so each has equally many $01$ and $10$ pairs. Pairs crossing into $Z$ give the entire difference $N_{01}-N_{10}=16\cdot8-12\cdot4=80$ in either word.
To check the first differing count, let $m_j$ be the number of zeros before position $j$. Each final one contributes $\binom{m_j}{2}$ to $N_{001}$. The lists of $m_j$ at ones within $A,B,Z$, starting each block at zero, are
$(0,5)$, $(0,1,2,3)$ and $(0,2,2,2,2,2,2,4)$.
Adding the numbers of zeros in preceding blocks gives
\[
 \begin{array}{c|c|r}
 D & \text{offsets at the five block starts} & \displaystyle N_{001}(D)=\sum_{j:i_j=1}\binom{m_j}{2}\\ \hline
 ABBAZ & (0,5,8,11,16) &1651\\
 BAABZ & (0,3,8,13,16) &1763 .
 \end{array}
\]

\subsection{The variance in Figure~\ref{fig:imbalance}}
\label{app:variance}

Projecting a growing solution onto the first input coordinate gives the variance in \eqref{eq:variance}. Related calculations use high-frequency expansions \citep{eckardt} or trace expansions for products of two matrices \citep{ando}. For this student we can follow the direction of the solution over one period.

Take any word with equal counts of the two sources. For small $h>0$, the leading eigenvalue of $G_D$ is $e^{P\nu(D)}>1$ since $\nu(D)\to4$. Start the undamped linear flow on its leading eigenvector oriented toward $v$. The equations $\dot a=\beta^\top w$ and $\dot w=a\beta$ preserve $a^2-\|w\|^2$, where $\beta$ is the current teacher moment. Over one period this quantity is multiplied by $e^{2P\nu(D)}$, so it vanishes. Thus $e_R=w/a$ is a periodic unit vector. It depends analytically on $h$ by the rank-one projection in Appendix~\ref{app:growth-bound} and the finite products along the period. At $h=0$ it equals $(1,0)^\top$, so $a,w_1>0$ throughout for small $h>0$.

Use time in units of visits, so $\beta=(4,2y_D')^\top$. The equation for $e_R$ and the expansion of its second coordinate are
\[
 e_R'=h\big(\beta-(\beta^\top e_R)e_R\big),\qquad
 e_{R,2}=h \varphi_1+h^2\varphi_2+O(h^3).
\]
Equating coefficients gives $\varphi_1'=2y_D'$ and $\varphi_2'=-4\varphi_1$. Periodicity of $\varphi_2$ forces $\langle \varphi_1\rangle=0$, hence $\varphi_1=2\widetilde y_D$. Returning to physical time, $\dot w_1/w_1=4/e_{R,1}$. Averaging over a period yields
\[
 \nu(D)=4\left\langle(1-e_{R,2}^2)^{-1/2}\right\rangle
       =4+8\langle \widetilde y_D^2\rangle h^2+O(h^4),
\]
where evenness removes the cubic term. The variance is positive since $y_D$ has slopes $\pm1$. Thus each balanced word has growth rate above $\gamma$ for sufficiently short visits.

For a hand calculation, sum $y_D$ and $y_D^2$ at the left endpoints of the visits. Write these sums as $S_1(D),S_2(D)$. A block of length $l$ starting at height $y_0$ contributes $S_1+ly_0$ and $S_2+2y_0 S_1+ly_0^2$, respectively, using the sums for that block starting at zero. Accumulating the slopes gives
\[
 \begin{array}{c|r|r|r}
 \text{block}&\text{change in height}&S_1&S_2\\ \hline
 A&-3&-9&31\\ B&1&3&3\\ Z&4&22&82
 \end{array}
 \qquad
 \begin{array}{c|c|r|r|c}
 D&\text{starting heights}&S_1&S_2&\text{range of }y_D\\ \hline
 ABBAZ&(0,-3,-2,-1,-4)&-80&252&[-5,1]\\
 BAABZ&(0,1,-2,-5,-4)&-80&364&[-6,2]
 \end{array}
\]
For a balanced word $S_1=N_{10}-N_{01}$, since each earlier slope contributes once per later position and equal-label pairs cancel. The curve closes, so $\langle y_D\rangle=S_1/L$. On a unit segment of slope $\pm1$, the integral of the square is the average of the squared endpoints minus $1/6$, by integrating the quadratic. Thus
\[
 \langle \widetilde y_D^2\rangle=\frac{S_2}{L}-\frac16-\left(\frac{S_1}{L}\right)^2
  =\begin{cases}32/15 & (ABBAZ),\\74/15 & (BAABZ).\end{cases}
\]
The maxima of $|\widetilde y_D|$ for the slow and fast orders are $3$ and $4$, respectively. Subtracting the slow growth rate from the fast one gives the coefficient $8(74-32)/15=112/5$.

\subsection{Matching at every depth}
\label{app:counting}

The complementary words in the Thue--Morse recursion have matching counts to increasing depth \citep{lejeune}. We give the argument directly for the substituted words. Let $\psi(0)=A$, $\psi(1)=B$. For any two polynomials $\mathcal X,\mathcal Y$ with constant term one,
\[
 \mathcal X\mathcal Y-\mathcal Y\mathcal X=(\mathcal X-\mathcal Y)(\mathcal Y-1)-(\mathcal Y-1)(\mathcal X-\mathcal Y).
\]
If $\mathcal X,\mathcal Y$ agree through degree $j$, the right side starts at degree at least $j+2$. Taking $\mathcal X=\mathcal N_{\psi(p_j)}$, $\mathcal Y=\mathcal N_{\psi(q_j)}$ proves agreement through degree $j+1$ for the next pair. Agreement at degree zero starts the induction. Multiplication by $\mathcal N_{Z_r}$ preserves agreement through $r$, so the counts of $\ws=\psi(p_r)Z_r$ and $\wf=\psi(q_r)Z_r$ agree through $r\ge n$.

Both prefixes contain $m=2^{r-1}$ copies of each block. Their counts of zeros and ones are $(8m,6m)$ and the suffix adds $(4,2m+4)$. Hence $L=8(2^r+1)$ with equal source counts. Every block, including the suffix, starts and ends with an isolated one. Each of the $2m+1$ circular joins gives a stretch of two ones. Including the joins, we obtain the following multisets, written as multiplicity times length,
\[
 \begin{array}{c|ccc}
 0 & m\times5 & 3m\times1 & 2\times2\\
 1 & (2m+1)\times2 & 2m\times1 & 1\times(2m+2).
 \end{array}
\]
The different maximum lengths rule out relabeling. The unique stretch of $2m+2$ ones fixes the middle of the palindromic suffix. A rotation must therefore align the two prefixes, and a reversal must align one with the reverse of the other. $A$ and $B$ are distinct palindromes of equal length. Reversal fixes $p_j,q_j$ at even $j$ and interchanges them at odd $j$, by induction in the recursion. For even $r$ both prefixes are palindromes. One starts with block $A$ and the other with block $B$, so neither alignment is possible.

\subsection{How the common suffix changes the growth rate}
\label{app:sharpness}

Before appending the suffix, the two products are similar. Each is obtained from the other by interchanging two invertible factors. The suffix changes the leading direction of the mixture while preserving the first matrix difference. We compute the projection of that difference to finish the proof of Lemma~\ref{lem:power} and the spectral part of Theorem~\ref{thm:main}.

We first compute the leading coefficient of the matrix difference. For any two starting blocks let $G^{(p)}_j,G^{(q)}_j$ be the products for $p_j,q_j$ after substitution, with initial products $I+hU+O(h^2)$ and $I+hV+O(h^2)$. Write $\operatorname{ad}_U V=[U,V]$. Then for $j\ge1$,
\begin{equation}
 \label{eq:block-difference}
 G^{(p)}_j-G^{(q)}_j=h^{j+1}\Delta_j+O(h^{j+2}),\qquad
 \Delta_j=2^{(j-1)(j-2)/2}\operatorname{ad}_{U+V}^{j-1}[V,U].
\end{equation}
Indeed $G^{(p)}_{j+1}=G^{(q)}_jG^{(p)}_j$ and $G^{(q)}_{j+1}=G^{(p)}_jG^{(q)}_j$, giving $[V,U]$ at $j=1$. For $j\ge1$, both $G^{(p)}_j$ and $G^{(q)}_j$ start with $I+2^{j-1}h(U+V)$. The next difference is $[G^{(q)}_j-I,G^{(p)}_j-G^{(q)}_j]$, so the next coefficient is $2^{j-1}[U+V,\Delta_j]$.

Write $\Kmat(\beta)$ for the matrix in \eqref{eq:linearization} with moment $\beta$. For $A,B$ we have $U=\Kmat(\beta_A)$ and $V=\Kmat(\beta_B)$ with the respective sums of moments
\[
 \beta_A=(28,-6)^\top,\qquad \beta_B=(28,2)^\top,\qquad
 \beta_{AB}=\beta_A+\beta_B=(56,-4)^\top .
\]
The commutator $[V,U]$ has input block $\Omega=\beta_B\beta_A^\top-\beta_A\beta_B^\top$ and all other entries zero. Commuting with $\Kmat(\beta_{AB})$ gives $\Kmat(-\Omega \beta_{AB})$. Put $\beta_\perp=-\Omega \beta_{AB}$, which is orthogonal to $\beta_{AB}$. The same multiplication gives
\[
 [\Kmat(\beta_{AB}),[\Kmat(\beta_{AB}),\Kmat(\beta_\perp)]]=\|\beta_{AB}\|^2\Kmat(\beta_\perp).
\]
Thus for even $r$, $\Delta_r=2^{(r-1)(r-2)/2}\|\beta_{AB}\|^{r-2}\Kmat(\beta_\perp)$. The prefix mean points along $\beta_{AB}$ in input space, whereas the full word has mean moment $(4,0)^\top$. On the full leading direction,
\[
 v^\top\Kmat(\beta_\perp)v=(\beta_\perp)_1
   =28(\beta_B-\beta_A)^\top \beta_{AB}=-896.
\]

Left multiplication by $G_{Z_r}=I+O(h)$ preserves the coefficient in \eqref{eq:block-difference}. The logarithm has derivative equal to the identity at $I$, giving
$H_{\ws}-H_{\wf}=h^r\Delta_r/L+O(h^{r+1})$. The derivative of the simple eigenvalue at $\bar J$ in direction $\Delta_r/L$ is $v^\top\Delta_r v/L$ \citep{perturb}. Taking the fast rate minus the slow rate and using evenness gives
\begin{equation}
 \label{eq:sharp-coefficient}
 \nuf-\nus=\kappa_n h^r+O(h^{r+2}),\qquad
 \kappa_n=\frac{112\cdot2^{(r-1)(r-2)/2}(56^2+4^2)^{(r-2)/2}}{2^r+1}>0 .
\end{equation}
By Appendix~\ref{app:variance}, $\nus>\gamma$ for short visits, so this difference equals $W$. If the counts also agreed through $r+1$, the bound in Appendix~\ref{app:growth-bound} would give $O(h^{r+2})$. Thus the first count difference is at length $r+1$.
\section{From the cubic coefficient to the limiting risk}
\label{app:sign}

The two signs in Lemma~\ref{lem:sign} call for different estimates.
For $c<0$ it suffices to keep every switch state near zero.
For $c>0$ we track the fast run until its relative loss $E_\gamma$ is negative,
then show that the gain survives any delay in the switch.

We fix the source fields and the two words. A bar denotes averaging
with their common frequencies $\pi_i$. The continuation field is
the undamped mixture field $\bar F^0$ minus $\lambda\theta$. Write
\[
 N_{i,3}(\theta)=\tfrac16\mathrm{D}^3 F_i^0(0)[\theta,\theta,\theta],
 \qquad Q_{\rm full}(\theta)=\theta^\top\bar N_3(\theta),
 \qquad c=Q_{\rm full}(v).
\]
Let $g>0$ be the gap below $\gamma$ in $\bar J$. In one dimension we
can omit the transverse estimates and take any $g>0$.
For either word $D$, let $\Pi_D$ denote the nonlinear map over its
period $P=Lh$ with decay. We work throughout in $b<\lambda<\nuf$.
These decays are bounded since $\nu(D)\le\max_i\|J_i\|$ by the
product bound on $G_D$. Constants denoted by $C$ may change from
line to line and are uniform for sufficiently small $h$ in this interval.

\subsection{A negative coefficient gives an invariant ball}
\label{app:negative}

Suppose $c<0$ and the fields are odd and $C^3$ locally.
Put $c_0=-c$, $q_\theta=\|\theta\|$ and $q_\perp=\|(I-vv^\top)\theta\|$.
The orthogonal projection of $\theta$ onto the leading direction
has squared norm $q_\theta^2-q_\perp^2$. Since the derivative of $Q_{\rm full}$ on the ball
of radius $q_\theta$ is bounded by $Cq_\theta^3$, we have
\[
 Q_{\rm full}(\theta)\le -c_0(q_\theta^2-q_\perp^2)^2+Cq_\theta^3q_\perp
 \le -c_0 q_\theta^4+2c_0q_\theta^2q_\perp^2+\tfrac g4 q_\perp^2+C' q_\theta^6 .
\]
The linear field contributes at most $-(\lambda-\gamma)q_\theta^2-gq_\perp^2$
to the radial inner product. Oddness gives a remainder $o(q_\theta^3)$
in the field after the cubic term, hence $o(q_\theta^4)$ in this inner product.
On the line $\theta=sv$ the field remainder is $o(s^3)$, so the
relative loss has remainder $o(s^4)$ when the field is a negative gradient.
Choosing $r_{\rm av}>0$ small enough to absorb $2c_0q_\theta^2q_\perp^2$ and
the remaining terms gives
\begin{equation}
 \theta^\top\bar F^\lambda(\theta)
 \le -(\lambda-\gamma)q_\theta^2-\tfrac g2q_\perp^2-\tfrac{c_0}2 q_\theta^4
 \qquad(q_\theta\le r_{\rm av}).
 \label{eq:negative-radial}
\end{equation}
Thus the common continuation stays in this ball and returns to zero,
since $\frac{\mathrm d}{\mathrm dt}q_\theta^2\le-c_0q_\theta^4$.

To control the ordered phase, start a period at $q_\theta\le r_{\rm av}/2$.
Let $M_{\rm loc}$ bound the derivatives of the source fields with decay in the larger ball.
Until first exit, Gronwall's inequality gives
$\|\theta(t)\|\le e^{M_{\rm loc}t}q_\theta$ and $\|\theta(t)-\theta\|\le(e^{M_{\rm loc}t}-1)q_\theta$
for time $t$ from period start. Taking $e^{M_{\rm loc}P}\le\sqrt2$ rules out
exit during the period. Replacing the state in each field by its initial
value now costs $O(P^2q_\theta)$ in the integral over a period. Hence
\[
 \Pi_D(\theta)=\theta+P\bar F^\lambda(\theta)+O(P^2q_\theta),\qquad
 \|\Pi_D(\theta)\|^2-q_\theta^2\le-c_0Pq_\theta^4+CP^2q_\theta^2 .
\]
On $r_{\rm av}/4\le q_\theta\le r_{\rm av}/2$ the right side is
nonpositive for short enough visits. Inside $r_{\rm av}/4$ the factor
$\sqrt2$ suffices. Induction keeps every period end in the smaller ball
and every intervening state in the basin of zero. This proves the
negative case for every finite switch.

\subsection{The exact linear part of a nonlinear period}
\label{app:period}

For the positive case we use the $C^5$ hypotheses of Lemma~\ref{lem:sign}.
The difference in rates can be much smaller than the error in a
linear approximation in $P$ of either rate. We therefore keep the
linear period map exact and average only the cubic term. On a fixed
small ball, with $q_\theta=\|\theta\|$, we have
\begin{equation}
 \begin{aligned}
 M_D&=\mathrm{D}\Pi_D(0)=e^{-\lambda P}G_D
       =I+P(\bar J-\lambda I)+O(P^2),\\
 \Pi_D(\theta)&=M_D\theta+P\bar N_3(\theta)
                 +O(P^2q_\theta^3+Pq_\theta^5).
 \end{aligned}
 \label{eq:period-cubic}
\end{equation}
Indeed, oddness and Taylor's formula give
$F_i^0(\theta)=J_i\theta+N_{i,3}(\theta)+O(q_\theta^5)$.
Every linear propagator within one period is $I+O(P)$, and the
state is $\theta+O(Pq_\theta)$ by the preceding short-time estimate.
In variation of constants, replacing the propagator by $I$ and
the argument of each cubic by $\theta$ costs $O(P^2q_\theta^3)$ in total.
The $O(q_\theta^5)$ remainder integrates to $O(Pq_\theta^5)$.
The time spent on source $i$ is $P\pi_i$, giving \eqref{eq:period-cubic}.

To identify the leading coordinate, apply perturbation theory for
a simple eigenvalue \citep{perturb} to $(G_D-I)/P=\bar J+O(P)$. The eigenvalue
continuing $\gamma$ is real by conjugation symmetry and equals
$\gamma+O(P)$. The remaining eigenvalues are bounded, with real parts
below it by a fixed gap. Since
$|1+P\zeta|^2=1+2P\operatorname{Re}\zeta+P^2|\zeta|^2$, this branch gives the
unique largest multiplier in modulus. In particular,
$\nu(D)=\gamma+O(P)$ and throughout the decay interval
$\lambda-\gamma=O(P)$.

For the word under consideration let $z_{R,D},z_{L,D}$ be its right
and left unit eigenvectors for this multiplier, oriented toward $v$.
Both equal $v+O(P)$. We drop the word subscript for the fast order.
Define
\[
 \ell_D=\frac{z_{L,D}^\top}{z_{L,D}^\top z_{R,D}},\qquad
 s_D=\ell_D\theta,\qquad y=\theta-s_D z_{R,D},\qquad
 \mu_D=e^{P(\nu(D)-\lambda)}.
\]
Write $s_+,s_-$ for $s_D$ under the fast and slow orders.
Both approach the projection $s=v^\top\theta$ as $P\to0$.
The linear map $M_D$ multiplies $s_D$ by $\mu_D$ and preserves
$\ker\ell_D$. For $y$ in this kernel,
$|v^\top y|\le CP\|y\|$. Thus
\[
 \|M_D y\|^2=\|y\|^2+2P y^\top(\bar J-\lambda I)y+O(P^2\|y\|^2)
 \le (1-2gP+O(P^2))\|y\|^2 .
\]
In particular, $\|M_Dy\|\le(1-gP/2)\|y\|$ for short enough visits.
The projections are uniformly bounded, so the norm
$\|\theta\|_{*,D}=\max\{|s_D|,\|y\|\}$ is uniformly equivalent to
the Euclidean norm for both words.

\subsection{The slow run stays in the basin of zero}
\label{app:slow}

There are two contraction rates to consider. The common continuation
contracts near zero at rate $\omega=\lambda-\gamma>0$ in the
linearization. Fix $C_{\rm nl}>0$ and $r_{\rm loc}>0$ such that
$\|F_i^0(\theta)-J_i\theta\|\le C_{\rm nl}\|\theta\|^3$ for
$\|\theta\|\le r_{\rm loc}$ on every source. Set
$r_{\rm in}=\min\{1,r_{\rm loc},\sqrt{\omega/(2C_{\rm nl})}\}$.
Then
\begin{equation}
 \theta^\top\bar F^\lambda(\theta)
 \le -\omega\|\theta\|^2+C_{\rm nl}\|\theta\|^4
 \le -\tfrac{\omega}{2}\|\theta\|^2
 \qquad(\|\theta\|\le r_{\rm in}).
 \label{eq:basin}
\end{equation}
Every switch in this ball gives exponential return to zero.

For the slow order the linear contraction rate is
$\omega_-=\lambda-\nus>0$. Since $\omega_-=O(P)$, the transverse
factor $1-gP/2$ is at most $e^{-\omega_-P}$ for small $P$.
In the slow order's norm, \eqref{eq:period-cubic} therefore gives
\[
 \|\Pi_{\ws}(\theta)\|_*
 \le\big(e^{-\omega_-P}+CP\|\theta\|_*^2\big)\|\theta\|_*.
\]
Both rates are at least $\lambda-b$. Take $a_0>0$ with
$Ca_0^2\le1/4$. On $\|\theta\|_*\le a_0\sqrt{\lambda-b}$ the
factor is at most $1-\omega_-P/4$, since
$1-e^{-\omega_-P}\ge\omega_-P/2$. During each period the Euclidean
norm is at most a fixed multiple of the starting $\|\theta\|_*$.
Reducing $a_0$ puts every such state in \eqref{eq:basin}.
Uniform norm equivalence gives a fixed $k>0$ for which
$\varepsilon\le k\sqrt{\lambda-b}$ suffices in every direction.

\subsection{The fast run grows in a cone}
\label{app:cone}

To use $c>0$ along a trajectory, we control how far it tilts away
from $v$. First consider $s_D>0$ and write primes for values one
period later. For either word, projecting \eqref{eq:period-cubic}
when $\|y\|\le s_D$ gives
\begin{equation}
 \begin{aligned}
 s_D'&=\mu_D s_D+Ps_D^3\{c+O(P+\|y\|/s_D+s_D^2)\},\\
 \|y'\|&\le (1-gP/2)\|y\|+C_y Ps_D^3 .
 \end{aligned}
 \label{eq:cone-step}
\end{equation}
Indeed, after dividing the cubic by $s_D^3$, its argument differs
from $v$ by $O(P+\|y\|/s_D)$ and $\ell_D=v^\top+O(P)$.

Choose $K\ge\max\{1,2C_y/g\}$. Then take $0<d<1/4$ small enough
that $Kd^2\le1$ and the braces are at least $c/2$ in the cone
$\|y\|\le Kd^2s_D$ for $s_D\le d$ and small $P$. For the fast order,
\begin{equation}
 s_+'\ge e^{\rho P}s_++\tfrac c2 Ps_+^3,\qquad
 \|y'\|\le (1-gP/2)Kd^2s_++C_y Pd^2s_+\le Kd^2s_+'.
 \label{eq:fast-growth}
\end{equation}
The cone thus contains the trajectory at period ends through its
first step to $s_+\ge d$.

At this exit, \eqref{eq:cone-step} bounds the last growth factor by
two, so $d\le s_+\le2d$. Taking $P\le d^2$ gives
$\theta=s_+v+O(d^3)$, including the tilt of $z_R$ from $v$.
Integrating the gradient of the relative loss along the radius yields
\begin{equation}
 \begin{aligned}
 E_\gamma(\theta)&=\tfrac12\theta^\top(\gamma I-\bar J)\theta
      -\tfrac14 Q_{\rm full}(\theta)+O(\|\theta\|^6)\\
 &=-\tfrac c4s_+^4+O(d^6)\le-\delta_{\rm exit},\qquad
 \delta_{\rm exit}=\tfrac18cd^4 .
 \end{aligned}
 \label{eq:exit-energy}
\end{equation}
The quadratic term sees only the transverse part, hence is $O(d^6)$.
Changing the argument of $Q_{\rm full}$ by $O(d^3)$ also costs $O(d^6)$ since
its derivative here is $O(d^3)$. We take $d$ small enough for the last
inequality before fixing the initial directions.

Choose $\alpha<1$ close enough to one that, on the cap $v^\top\xi>\alpha$,
both words start inside their cones with $s_{D,0}\ge\varepsilon/2$.
This is possible uniformly for small $P$ since the projections
converge to $vv^\top$. The bound in \eqref{eq:initial} puts $s_{D,0}<d$
as $\lambda-b=O(P)$. On the opposite cap local oddness reflects
the trajectory up to exit and gives the same loss there.
By \eqref{eq:fast-growth}, the fast run exits at a period end by time
\[
 \rho^{-1}\log(2d/\varepsilon)+P\le t_+ ,
\]
where the extra period allows for rounding and $2d e^{\rho P}<1$.

\subsection{A negative sublevel protects the improvement}
\label{app:capture}

We show that any period end satisfying \eqref{eq:exit-energy}
guarantees learning for every subsequent switch, including switches
inside visits. The argument works for either word and any fixed
$\delta_{\rm exit}>0$ with $E_\gamma\le-\delta_{\rm exit}$ at entry.

Since $\gamma>0$ and $R$ is bounded below, $E_\gamma$ has compact
sublevel sets. For a real analytic function $E$, the {\L}ojasiewicz
gradient inequality \citep{absil} gives, near each critical point $x$,
\[
 \|\nabla E(\theta)\|\ge c_x|E(\theta)-E(x)|^{\eta_x},
 \qquad c_x>0,\quad 0\le\eta_x<1,
 \quad E(\theta)\ne E(x).
\]
Thus nearby critical points all have value $E(x)$. If the compact
band $-\delta_{\rm exit}\le E_\gamma\le0$ contained infinitely many
critical values, we could take critical points with distinct values
converging to a critical point, contradicting this property. Choose a negative
level $E_*$ in $(-\delta_{\rm exit},-\delta_{\rm exit}/2)$ on which
$\nabla E_\gamma$ never vanishes.
The segment from zero to the entry state crosses this level.

For some $a_*>0$, the gradient norm is bounded below by $m_*>0$
on $|E_\gamma-E_*|\le a_*$. On a compact neighborhood of
$\{E_\gamma\le E_*+a_*\}$ the source velocities and derivatives
are bounded. Thus for short enough visits a partial period moves
the state by $O(P)$, and integrating over a full period gives
$\Pi_D(\theta)=\theta-P\nabla E_\lambda(\theta)+O(P^2)$. Taylor expansion yields
\begin{equation}
 E_\gamma(\Pi_D(\theta))-E_\gamma(\theta)
 =-P\|\nabla E_\gamma(\theta)\|^2+O(P^2+P|\lambda-\gamma|).
 \label{eq:capture-step}
\end{equation}
The increment on the band is at most $-Pm_*^2/2$ since
$\lambda-\gamma=O(P)$. Below the band the change is $O(P)<a_*$.
Consequently the period map preserves $\{E_\gamma\le E_*\}$.
At any later phase the displacement bound gives
$E_\lambda(\theta(T))\le E_*+O(P+|\lambda-\gamma|)\le E_*/2$.
After the switch, $\dot E_\lambda=-\|\nabla E_\lambda\|^2$ and
$R-R(0)\le E_\lambda$, so $\Delta R\ge\delta=-E_*/2$ throughout.

The continuation stays in the compact set $\{E_\gamma\le0\}$
and exists for all later times. To see that it converges to one point,
take an accumulation point $x$. The squared gradient is integrable
and uniformly continuous along the trajectory, hence tends to zero.
Thus $x$ is critical and $\Delta E=E_\lambda(\theta)-E_\lambda(x)$ decreases
to zero. If $\Delta E$ reaches zero, the trajectory is stationary thereafter.
Otherwise the gradient inequality gives
$-\frac{\mathrm d}{\mathrm dt}(\Delta E)^{1-\eta_x}\ge (1-\eta_x)c_x\|\dot\theta\|$
near $x$. At a sufficiently late entry close to $x$, the resulting
length bound $(\Delta E)^{1-\eta_x}/[(1-\eta_x)c_x]$ is smaller than the
distance to the edge of the neighborhood. The trajectory therefore
stays there and converges to $x$. This completes Lemma~\ref{lem:sign}.

\subsection{The two moments and the Gaussian teachers}
\label{app:moments}

\paragraph{The teacher and student contributions.}
Use the odd activation with $\sigma'(0)=1$ and $\sigma'''(0)$
defined, and assume $\bar\beta\ne0$. We take the source risks to be
locally $C^6$ with up to six differentiations allowed under
the expectation. By \eqref{eq:linearization}, $\gamma=\|\bar\beta\|$
and $v=(1,e)/\sqrt2$ with $e=\bar\beta/\gamma$. For the mixture
expectation define
\[
 c_{\rm teach}=\begin{cases}
 \frac{\sigma'''(0)}{6}\E[f_*X_e^3] & \sigma'''(0)\ne0,\\
 0 & \sigma'''(0)=0,
 \end{cases}
 \qquad
 c_{\rm stud}=\tfrac12\E[X_e^2].
\]
In the first case assume $\E|f_*X_e^3|<\infty$.
The second moment is finite since
$\partial_t^2\partial_a^2 R(a,te)|_{(0,0)}=2\E[X_e^2]$,
and positive since $\E[f_*X_e]=\gamma>0$.

On $\theta=sv$ the prediction terms of degrees two and four are
$s^2 X_e/2$ and $s^4\sigma'''(0) X_e^3/24$.
In the half squared error, the square of the former contributes
$c_{\rm stud}s^4/4$ and the product of the latter with the teacher
contributes $-c_{\rm teach}s^4/4$. Since the derivative of
$E_\lambda(sv)$ is $-v^\top\bar F^\lambda(sv)$, integrating its
Taylor expansion gives the quartic term $-cs^4/4$.
Thus $c=c_{\rm teach}-c_{\rm stud}$, proving \eqref{eq:moments}.

\paragraph{Equal linearizations and opposite signs.}
In the two Gaussian sources of Section~\ref{sec:setup},
$X_1$ is standard normal. For the activation used there,
Gaussian integration by parts gives
\begin{equation}
 \E[X_1\sigma(tX_1)]=\frac{t}{\sqrt{1+t^2}},\qquad
 \E[X_1^3\sigma(tX_1)]=\frac{3t}{\sqrt{1+t^2}}
                         -\frac{t^3}{(1+t^2)^{3/2}}.
 \label{eq:gaussian-moments}
\end{equation}
Indeed, the first identity averages $t e^{-t^2 X_1^2/2}$.
For the second, integrating three times gives
$\E[(X_1^3-3X_1)\sigma(tX_1)]
=t^3\E[(t^2X_1^2-1)e^{-t^2X_1^2/2}]$.
Rescaling the Gaussian density gives
$\E[X_1^2e^{-t^2X_1^2/2}]=(1+t^2)^{-3/2}$.

For the original teacher \eqref{eq:teachers} this gives $\E[f_* X_1]=-48+52=4$ and
$\E[f_*X_1^3]=-120+572/5=-28/5$. For the control teacher
\eqref{eq:control}, the same formulas give $4$ and $10$.
In source $i$, $\E_i[X_2\mid X_1]=(2i-1)X_1/2$.
Both teachers thus give $\beta_i=(4,2(2i-1))^\top$.
Equal frequencies give $X_e=X_1$, so $\sigma'''(0)=-1$
yields $c=13/30$ and $c=-13/6$, respectively.

\paragraph{Regularity and Theorem~\ref{thm:main}.}
The activation and its first six derivatives are bounded.
On bounded parameter sets each differentiated sample loss is therefore
dominated by a constant times $1+\|X\|^6$ for these bounded teachers.
To verify analyticity, use the Gaussian kernel \citep{williams}
\begin{equation}
 \E_i[\sigma(\widetilde w^\top X)\sigma(w^\top X)]
 =\arcsin\!\left(\frac{\widetilde w^\top\Sigma_i w}
 {\sqrt{(1+\widetilde w^\top\Sigma_i\widetilde w)(1+w^\top\Sigma_i w)}}\right).
 \label{eq:gaussian-kernel}
\end{equation}
For a standard normal $G$, $\sigma(t)=\sqrt{\pi/2}\,\E[\sgn(t+G)]$.
Adding independent copies of $G$ to the two projections gives a
Gaussian pair with correlation $\varrho$ equal to the displayed argument.
After standardization the pair consists of projections of a planar
standard Gaussian onto axes at angle $\arccos \varrho$. Uniformity of its
polar angle gives sign disagreement probability $\arccos(\varrho)/\pi$.
Multiplying the expected sign product by $\pi/2$ gives $\arcsin \varrho$.
The unit noise variances ensure $|\varrho|<1$ for finite weights.
The source risks are thus analytic everywhere and nonnegative.
Simultaneous reversal of $a,w$ preserves the prediction, so the
source fields are odd. Lemma~\ref{lem:sign} now applies with $c>0$
to the matched orders of Appendix~\ref{app:growth}, which proves
Theorem~\ref{thm:main}.

\paragraph{Global return for the control teacher.}
Let $\mathcal C_i(w)=\E_i[f_{\rm ctl}\sigma(w^\top X)]$ and
$S_i(w)=\E_i[\sigma(w^\top X)^2]$. Put
$q_i=w^\top\Sigma_i w$ and $k_i=w_1+(2i-1)w_2/2$, so $k_i^2\le q_i$
by Cauchy--Schwarz. From \eqref{eq:gaussian-kernel},
\[
 \mathcal C_i(tw)=4\sqrt2\,\arcsin\!\frac{tk_i}{\sqrt{2(1+t^2q_i)}},
 \qquad
 \frac{\mathrm d}{\mathrm dt}\mathcal C_i(tw)=
 \frac{4k_i}{(1+t^2q_i)\sqrt{1+t^2(q_i-k_i^2/2)}}.
\]
This derivative has magnitude at most $4|k_i|$. Integrating from
zero to one gives $|\mathcal C_i(w)|\le4|k_i|$, and taking $t=1$
gives $|w^\top\nabla\mathcal C_i(w)|\le4|k_i|$.
Also $S_i(tw)=\arcsin(t^2q_i/(1+t^2q_i))$ is nonnegative and
nondecreasing for $t\ge0$. Thus the term $a^2S_i(w)/2$ in the risk
can only decrease the squared norm under gradient flow.
The remaining variable term $-a\mathcal C_i(w)$ contributes
$a(\mathcal C_i+w^\top\nabla\mathcal C_i)$ to $\theta^\top F_i^0$.
Since $(|k_0|+|k_1|)/2=\max\{|w_1|,|w_2|/2\}\le\|w\|$,
the continuation on the equal mixture satisfies
\[
 \tfrac12\frac{\mathrm d}{\mathrm dt}\|\theta\|^2
 \le 8|a|\|w\|-\lambda\|\theta\|^2
 \le-(\lambda-4)\|\theta\|^2 .
\]
For $\lambda>4$ this gives return from every switch state.
\section{How early the limiting risks can differ}
\label{app:time}

Assume the positive case of Lemma~\ref{lem:sign}. We bound
$T_{\inf}$ from below by a time up to which both runs still return
to zero. For an upper bound on the caps we use the period end at
which the fast run reaches \eqref{eq:exit-energy}.

\subsection{An early switch leaves both runs in the basin of zero}
\label{app:early}

Let $\Phi_D(t,s)$ propagate the linearized dynamics with decay
under word $D$ from time $s$ to $t$. For both orders,
\begin{equation}
 \|\Phi_D(t,s)\|\le\Gamma e^{\rho(t-s)}
 \qquad(0\le s\le t),
 \label{eq:phase-bound}
\end{equation}
with a fixed $\Gamma\ge1$ for all short enough visits and all decays
in \eqref{eq:decay}. Indeed, in the norm of Appendix~\ref{app:period},
each full period has operator norm at most $e^{\rho P}$.
Split off the two partial periods at the ends of $[s,t]$.
Each partial propagator is uniformly bounded, as is the entire
propagator if both times lie in one period. Converting back to
Euclidean norm gives \eqref{eq:phase-bound} with the exact rate $\rho$.

Take $\Gamma\varepsilon<r_{\rm in}$ from \eqref{eq:basin} and put
$C_{\rm int}=\Gamma C_{\rm nl}$. Until the norm first reaches
$r_{\rm in}$, variation of constants gives
\[
 \|\theta(t)\|\le B_{\rm cmp}(t)
 :=\Gamma\varepsilon e^{\rho t}
   +C_{\rm int}\int_0^t e^{\rho(t-s)}\|\theta(s)\|^3\,\mathrm{d}s .
\]
Since $B_{\rm cmp}'\le\rho B_{\rm cmp}+C_{\rm int}B_{\rm cmp}^3$, it is bounded above by the
solution of $Y_{\rm cmp}'=\rho Y_{\rm cmp}+C_{\rm int}Y_{\rm cmp}^3$ with $Y_{\rm cmp}(0)=\Gamma\varepsilon$.
The quantity $Y_{\rm cmp}^{-2}+C_{\rm int}/\rho$ decays at rate $2\rho$.
Thus $Y_{\rm cmp}$ first reaches $r_{\rm in}$ at
\begin{equation}
 \tau=\frac{1}{2\rho}\log
 \frac{(\Gamma\varepsilon)^{-2}+C_{\rm int}/\rho}
      {r_{\rm in}^{-2}+C_{\rm int}/\rho}
 \ \ge\ t_+-\frac{1}{\rho}\log\!\left(
       \Gamma\sqrt{r_{\rm in}^{-2}+C_{\rm int}/\rho}\right).
 \label{eq:early-time}
\end{equation}
An earlier first hit by either run would violate the comparison.
By continuity every switch through $\tau$ therefore gives return
in all directions. For $t\le\tau$, the same solution satisfies
\[
 \frac{Y_{\rm cmp}(t)^2}{1+C_{\rm int}Y_{\rm cmp}(t)^2/\rho}
 =\frac{(\Gamma\varepsilon)^2e^{2\rho t}}
 {1+C_{\rm int}(\Gamma\varepsilon)^2/\rho},
\]
so $\|\theta(t)\|\le
\Gamma\sqrt{1+C_{\rm int}r_{\rm in}^2/\rho}\,\varepsilon e^{\rho t}$.

For fixed $h,\lambda$ the term subtracted from $t_+$ in
\eqref{eq:early-time} is constant.
On the caps, Appendix~\ref{app:cone} gives the upper bound $t_+$
for sufficiently small $\varepsilon$. Hence
$T_{\inf}=t_++O_{h,\lambda}(1)$ as $\varepsilon\downarrow0$,
uniformly on the caps. The upper bound uses a period end and the
lower bound covers every phase. Thus for words of equal length the
estimate also holds when restricting switches to whole periods.
Under Lemma~\ref{lem:power}
we have $\rho\le W\le\nuf-\nus\le C_nh^r$. The coefficient
of $\log(1/\varepsilon)$ is thus at least $1/(C_nh^r)$.
At midpoint decay in Theorem~\ref{thm:main} this coefficient is
$2/W\sim 2/(\kappa_n h^r)$ as $h\downarrow0$.

\subsection{The relevant amplitude in the joint limit}
\label{app:joint}

When the decay interval shrinks, the radius in the comparison and
the amplitude at which cubic growth becomes effective can both
shrink. Fix $0<\zeta_{\min}\le\zeta_{\max}<1$ and suppose
$\zeta_{\min}\le(\lambda-b)/W\le\zeta_{\max}$. Then
\[
 \omega\ge\zeta_{\min}W,\qquad (1-\zeta_{\max})W\le\rho\le W .
\]
Thus $r_{\rm in}^{-2}+C_{\rm int}/\rho\le C/W$ for small $h$,
by \eqref{eq:basin}. Choose $k'>0$ sufficiently small that
$\varepsilon\le k'\sqrt W$ implies $\Gamma\varepsilon<r_{\rm in}$,
$\varepsilon\le k\sqrt{\lambda-b}$ and $\varepsilon\le\sqrt\rho$.
For these initializations \eqref{eq:early-time} yields
$\rho T_{\inf}\ge\log(\sqrt W/\varepsilon)-\log(\Gamma\sqrt C)$.

On the caps, use the positive coordinate after reflection if needed.
Take $h$ small enough that $\sqrt\rho<d$. By \eqref{eq:fast-growth}
the fast run reaches $s_+\ge\sqrt\rho$ by
$\rho^{-1}\log(2\sqrt\rho/\varepsilon)+P$. From then until exit,
put $x=cPs_+^2/2\le1$. One step gives $s_+'\ge s_+(1+x)$ and
\[
 s_+^{-2}-(s_+')^{-2}
 \ge s_+^{-2}\big[1-(1+x)^{-2}\big]
 =\frac{cP}{2}\frac{2+x}{(1+x)^2}\ge \frac{cP}{4}.
\]
Since $s_+^{-2}$ starts this stage at most $1/\rho$, exit takes at
most another $4/(c\rho)+P$. At that period end the fast run learns
upon switching and the slow run returns to zero. Multiplying the
time bounds by $\rho$ and using $\rho\le W$ gives
\[
 \rho T_{\inf}=\log(\sqrt W/\varepsilon)+O_{\zeta_{\min},\zeta_{\max}}(1)
\]
uniformly on the caps for $0<\varepsilon\le k'\sqrt W$.
For equal-length words the bounds again apply to whole-period switches.

\subsection{Why larger initializations can make the slow run learn}
\label{app:large-start}

A vanishing initial norm alone does not ensure that the slow run returns to zero.
For the orders of Theorem~\ref{thm:main} we have $b=\nus$.
At midpoint decay $\omega_-=W/2$. Suppose $h,\varepsilon\downarrow0$
with $W=o(\varepsilon^2)$. Eventually $\omega_-<c\varepsilon^2/16$.
On the same caps the slow run starts in its cone with
$\varepsilon/2\le s_{-,0}<d$, up to reflection. While $s_{-,0}\le s_-<d$
in the cone, \eqref{eq:cone-step} gives
\[
 s_-'\ge(1-\omega_-P)s_-+\tfrac c2 Ps_-^3\ge s_-+\tfrac c4 Ps_-^3 .
\]
The transverse bound in \eqref{eq:fast-growth} only needs $s_-'\ge s_-$,
so this step preserves the cone. The increment is at least
$cPs_{-,0}^3/4$ until exit. Hence the slow run also reaches
\eqref{eq:exit-energy} in finite time and learns after every
sufficiently late switch by Appendix~\ref{app:capture}.
\section{Explicit bounds for the two Gaussian sources}
\label{app:explicit}

We prove the guarantee in Section~\ref{sec:cost} for the orders in
\eqref{eq:running-orders}, $0<h\le1/80$, $\nus<\lambda<\nuf$ and
initial norms satisfying the explicit bound on $\varepsilon$ in Table~\ref{tab:conditions}. The slow run stays in a ball
from which the common continuation returns to zero. To follow the fast run
for arbitrarily many periods, we find a region preserved by each source.
Inside it we track how far the run has moved along the growing direction.
For $|v^\top\xi|>.30$ and $T\ge t_+$ this gives $\Delta R>.003$ from
the switch onward. The stationary equations give $\Delta R>1.04$ at the limit.

\subsection{Growth rates and linear solutions throughout a period}
\label{app:finite-linear}

The two rates can be ordered by bounding each one separately. Write
$\theta=(a,w)$, $w=(x,p)$ and $j=2i-1$ on source $i$. Then
$\beta=\beta_i=(4,2j)$, $|\beta|=M=\sqrt{20}$ and $v=(1,1,0)/\sqrt2$.
We use the original time units. For these two words $P=40h\le1/2$.

\paragraph{Leading directions.}
At phase $t$ write the unit right and left leading eigenvectors of the
linear period map starting there as $z_R(t)=(1,e_R(t))/\sqrt2$ and
$z_L(t)=(1,e_L(t))/\sqrt2$. Their spatial directions have unit norm and satisfy
\[
 \nu_R=\beta\cdot e_R,\qquad e_R'=\beta-\nu_R e_R,\qquad
 \nu_L=\beta\cdot e_L,\qquad e_L'=-\beta+\nu_L e_L .
\]
Indeed, for the right direction $e_R=w/a=(\cos\phi,\sin\phi)$ the linear
flow gives $\phi'=2j\cos\phi-4\sin\phi$. It preserves
$|\phi|\le\arctan(1/2)$, so the period map has a fixed angle there.
Since $\nu_R>0$ on this interval, the corresponding multiplier without decay
is $\exp(\int_0^P \nu_R)>1$. The undamped map preserves $a^2-|w|^2$,
making its inverse similar to its transpose. Its determinant is one since the
generators have trace zero. Thus the other multipliers are the reciprocal
and one. Reversing the visits transposes the product because each factor
is symmetric, giving $e_L$ by time reversal. Decay leaves both directions
unchanged.

\paragraph{Tilt away from the first input coordinate.}
For either word $D$, the centered imbalance gives a periodic primitive
$b_\perp(t)=2h \widetilde y_D(t/h)$ of $2j$. By Appendix~\ref{app:variance},
$\|b_\perp\|_\infty$ is $6h$ for $\ws$ and $8h$ for $\wf$, and the respective
period averages $\langle b_\perp^2\rangle$ are $4h^2(32/15)$ and $4h^2(74/15)$.
The second component satisfies $(e_{R,2}-b_\perp)'=-\nu_R e_{R,2}$. Hence
\begin{equation}
 e_{R,2}(t)=b_\perp(t)-\int_{-\infty}^t \nu_R(s)\exp\!\left(-\int_s^t \nu_R(q)\,\mathrm{d}q\right)b_\perp(s)\,\mathrm{d}s .
 \label{eq:finite-primitive}
\end{equation}
The integral averages $b_\perp$ with positive weights of mass one, giving
$X_*=\|e_{R,2}\|_\infty\le16h\le.2$.
To sharpen this estimate, solve $e_{R,2}'+4e_{R,2}=b_\perp'+(4-\nu_R)e_{R,2}$ instead.
Let $\mathcal K$ denote convolution over $0\le s\le P$ with kernel
$4e^{-4s}/(1-e^{-4P})$. Then
$e_{R,2}=b_\perp-\mathcal K b_\perp+\mathcal K[(4-\nu_R)e_{R,2}]/4$.
Subtracting $1/P$ from the kernel acting on the centered $b_\perp$ and applying
Cauchy--Schwarz gives
$\|\mathcal K b_\perp\|_\infty^2\le \langle b_\perp^2\rangle(2P\coth(2P)-1)$.
As $|4-\nu_R|\le4(1-\sqrt{1-X_*^2})+2X_*$, we obtain
\[
 X_*(\sqrt{1-X_*^2}-X_*/2)\le
 8h+2h\sqrt{(74/15)(2P\coth(2P)-1)}<.13112 .
\]
Here $s\coth s$ increases for $s>0$. The left side increases on $[0,.2]$
and exceeds $.13112$ at $.143$.
Reversal reflects and negates the centered primitive, so the bounds for
both directions are
\begin{equation}
 |e_{R,2}|,|e_{L,2}|<.143,\qquad 3.66<\nu_R,\nu_L<4.29 .
 \label{eq:finite-tilt}
\end{equation}

\paragraph{Bounds on the growth rates.}
Since $e_{R,1}'=4-\nu_R e_{R,1}$,
$\nu(D)=\langle \nu_R\rangle=\langle4/e_{R,1}\rangle$.
We compare $\langle e_{R,2}^2\rangle$ with the known variance of $b_\perp$.
First, averaging $(e_{R,2}-b_\perp)'(e_{R,2}-b_\perp)$ gives
$\langle \nu_R e_{R,2}^2\rangle=\langle \nu_R e_{R,2} b_\perp\rangle$.
Put $\nu_{\min}=3.66$, $\nu_{\max}=4.29$ and $\nu_{\rm eff}=\langle \nu_R e_{R,2}^2\rangle/\langle e_{R,2}^2\rangle$,
where $e_{R,2}$ cannot vanish identically since $e_{R,2}'=2j-\nu_R e_{R,2}$.
By Cauchy--Schwarz and $\nu_R^2\le(\nu_{\min}+\nu_{\max})\nu_R-\nu_{\min}\nu_{\max}$,
\[
 \langle e_{R,2}^2\rangle\le\frac{(\nu_{\min}+\nu_{\max})\nu_{\rm eff}-\nu_{\min}\nu_{\max}}{\nu_{\rm eff}^2}\langle b_\perp^2\rangle
 \le\frac{(\nu_{\min}+\nu_{\max})^2}{4\nu_{\min}\nu_{\max}}\langle b_\perp^2\rangle<1.008\langle b_\perp^2\rangle .
\]
For the reverse bound, $b_\perp-e_{R,2}+\langle e_{R,2}\rangle$ has mean zero and derivative
$\nu_R e_{R,2}$. Its nonzero Fourier frequencies have magnitude at least $2\pi/P$,
so $\|b_\perp\|_2\le(1+4.29P/(2\pi))\|e_{R,2}\|_2$. Using
$2e_{R,2}^2\le4/e_{R,1}-4=4e_{R,2}^2/[e_{R,1}(1+e_{R,1})]\le2.034e_{R,2}^2$ now gives
\begin{equation}
 9.4h^2<\nus-4<17.6h^2,\qquad 21.9h^2<\nuf-4<40.5h^2 .
 \label{eq:finite-heights}
\end{equation}
In particular $4<\nus<\nuf$. For $\nus<\lambda<\nuf$ we have
$0<\omega=\lambda-4<40.5/80^2<.00633$ and $0<\rho<.00633$.

\paragraph{Linear amplification at any phase.}
The identity $\nu_R=4/e_{R,1}-(\log e_{R,1})'$ also bounds the deviation
from exponential growth. Over a fraction $f$ of a period the integral of
a centered function is bounded in absolute value by $Pf(1-f)$ times its
range, by comparing the means on that part and its complement. Removing
whole periods and using time reversal gives, for $k\in\{R,L\}$ and $s\le t$,
\begin{equation}
 \left|\int_s^t(\nu_k-\nu(D))\right|
 \le-\tfrac12\log(1-.143^2)+\tfrac P4(4/\sqrt{1-.143^2}-4)<.016 .
 \label{eq:finite-phase}
\end{equation}
At each phase the projections associated with $\R z_R\oplus z_L^\perp$ have norm
$1/(z_L^\top z_R)\le1/(1-.143^2)$, as seen on the plane of the two vectors.
The component along $z_R$ grows by $\exp\int_s^t(\nu_R-\lambda)$.
On the invariant complement $a=-e_L\cdot w$, so
$2a\beta\cdot w\le(M-\nu_L)|w|^2$ by the largest eigenvalue of
$-e_L\beta^\top-\beta e_L^\top$. Thus the norm contracts at rate at least
$\lambda-M+\nu_L>3.18$. Since $\nu(D)-\lambda>-.00633$, adding the
two estimates gives
\begin{equation}
 \|\Phi_D(t,s)\|\le\Gamma e^{(\nu(D)-\lambda)(t-s)},\qquad
 \Gamma=2.1>\frac{1+e^{.016}}{1-.143^2}.
 \label{eq:finite-propagator}
\end{equation}

\subsection{The source fields and an invariant region}
\label{app:finite-fields}

We need the fields both near zero and at weights large enough to give
a fixed risk improvement. For the current source let
\[
 k_i=x+jp/2,\qquad q=w^\top\Sigma_i w=k_i^2+3p^2/4,\qquad
 \zeta=(1+3p^2/4)^{-1/2},\qquad \tau_x=\zeta k_i,\qquad \tau_i=k_i/\sqrt{1+q}.
\]
The Gaussian kernel \eqref{eq:gaussian-kernel} gives the cross moment
$C=\E_i[f_*(X)\sigma(w^\top X)]$ and second moment
$S(q)=\E_i[\sigma(w^\top X)^2]$ as
\begin{align*}
 C&=\mathcal C(\tau_i)=C_\parallel(\tau_x),&
 \mathcal C(\tau_i)&=-48\sqrt2\arcsin(\tau_i/\sqrt2)+26\sqrt5\arcsin(2\tau_i/\sqrt5),\\
 C_\parallel(\tau_x)&=\mathcal C(\tau_x/\sqrt{1+\tau_x^2}),&
 S(q)&=\arcsin(q/(1+q)),\qquad S'(q)=\frac1{(1+q)\sqrt{1+2q}} .
\end{align*}
Consequently the current field $F=F_i^\lambda=F_i^0-\lambda\theta$ and the mixture risk obey
\begin{equation}
 F_a=C-(\lambda+S)a,\qquad
 F_w=a\nabla C-a^2 S'(q)\Sigma_i w-\lambda w,\qquad
 \Delta R=a\bar C-a^2\bar S/2 ,
 \label{eq:finite-field}
\end{equation}
where a bar averages the two sources and $\nabla$ acts on $w$.

\paragraph{The cubic remainder.}
The derivative along the first coordinate controls all the local estimates.
Differentiating $C_\parallel$ gives
\[
 C_\parallel'(\tau_x)=\frac{\mathcal D(\tau_x^2)}{1+\tau_x^2},\qquad
 \mathcal D(y)=52(1+y/5)^{-1/2}-48(1+y/2)^{-1/2}.
\]
For $0\le\tau_x\le.36$ we have
\begin{equation}
 \frac{\tau_x^2(2.8-4.5\tau_x^2)}{1+\tau_x^2}\le C_\parallel'(\tau_x)-4\le2.8\tau_x^2,
 \qquad 0\le C_\parallel''(\tau_x)\le6\tau_x .
 \label{eq:finite-derivative}
\end{equation}
The first lower bound uses the linear lower and quadratic upper Taylor
polynomials for the first and second inverse square roots, respectively.
For $0\le y\le .36^2$,
$5.7<\mathcal D'(y)=12(1+y/2)^{-3/2}-5.2(1+y/5)^{-3/2}\le6.8$.
This gives the upper bound on $C_\parallel'$ and, using
$4(1+y)\le\mathcal D(y)\le4+6.8y$, both bounds on
$C_\parallel''=2\tau_x[(1+y)\mathcal D'-\mathcal D]/(1+y)^2$ at $y=\tau_x^2$.

Put $N=F-(J_i-\lambda I)\theta$ and $e_2=(0,1)$.
To display the contribution of the second coordinate, write
\begin{equation}
 \begin{aligned}
 N_a&=C_\parallel(\tau_x)-4k_i-aS,\qquad
 \mathcal T=a[\zeta C_\parallel'(\tau_x)-4]-a^2 S'(q)k_i ,\\
 N_w&=\mathcal T\,\beta/4-\tfrac34 e_2 p
       [ak_i\zeta^3 C_\parallel'(\tau_x)+a^2 S'(q)] .
 \end{aligned}
 \label{eq:finite-nonlinear}
\end{equation}
For $\|\theta\|\le.1$, use $|k_i|\le\sqrt{1.25}|w|$,
$4(1-\zeta)\le1.5p^2$ and \eqref{eq:finite-derivative} at $|\tau_x|$ to get
\[
 |C-4k_i|\le(2.8/3)|k_i|^3+1.5|k_i|p^2,\qquad
 |\zeta C_\parallel'(\tau_x)-4|\le2.8k_i^2+1.5p^2 .
\]
Since $S'\le1$, $S\le q\le1.5|w|^2$ and $C_\parallel'<4.1$ here,
substitution in \eqref{eq:finite-nonlinear} gives
$\|N\|\le |N_a|+|N_w|\le40\|\theta\|^3$. Thus $C_{\rm nl}=40$ works for both
sources and their mixture on the ball of radius $r_{\rm loc}=.1$.

\paragraph{A region preserved by each source.}
Consider the truncated cone
\begin{equation}
 0\le a\le2.15,\qquad x\ge2|p|,\qquad a\le2.6x .
 \label{eq:finite-cone}
\end{equation}
Here $.75x\le k_i\le1.25x$ and $q\le1.75x^2$.
On $[0,1]$ the series for
$\mathcal C'(\tau_i)=52(1-.8\tau_i^2)^{-1/2}-48(1-.5\tau_i^2)^{-1/2}$
has nonnegative coefficients. Hence $\mathcal C\le \tau_i\mathcal C'$ and
$4\tau_i\le\mathcal C(\tau_i)\le4\tau_i+7.1\tau_i^3$, since
$\mathcal C(1)=26\sqrt5\arctan 2-48\sqrt2\,\pi/4<11.1$.
The last bound follows by writing $\arctan 2=\pi/2-\arctan(1/2)$ and
truncating the alternating series at degree seven.
Thus $F_a\ge0$ at $a=0$. At $a=2.15$ we have $F_a<0$ since
$S\ge \tau_i^2+\tau_i^6/6$ and $2.15(4+\tau_i^2+\tau_i^6/6)-4\tau_i-7.1\tau_i^3$
decreases to a positive value at $\tau_i=1$.

On the face $p=x/2$ we have
\[
 F_p-F_x/2=a C_x[j/2-1/2-(3/4)pk_i\zeta^2]-(3/8)a^2 S'(q)jx .
\]
For $j=1$ this is nonpositive. For $j=-1$ use
$C_x=\mathcal C'(\tau_i)\zeta^{-2}/(1+q)^{3/2}$, which gives
$C_x/S'(q)\ge4\zeta^{-2}\ge4\sqrt{3/4}\,x\ge(3/8)ax$.
Reflection covers $p=-x/2$. On $a=2.6x$ with $0<x\le2.15/2.6$,
using $\mathcal C\le \tau_i\mathcal C'$ and $C_x/S'\ge4$ gives
\[
 \frac{F_a-2.6F_x}{x C_x}
 \le1.25(1+1.75x^2)+1.25(2.6)^3x^2/4-(2.6)^2<0 .
\]
The vertex is stationary. These face inequalities give invariance for
both source fields with decay and the continuation field. Indeed, at the nearest point
$\theta_c$ of the cone to $\theta$, the vector $\theta-\theta_c$ is an
outward normal, so $(\theta-\theta_c)^\top F(\theta_c)\le0$.
Keeping $\theta_c$ fixed for a forward time increment bounds the upper
derivative of the squared distance by
$2(\theta-\theta_c)^\top(F(\theta)-F(\theta_c))$.
Local Lipschitz continuity and Gronwall's inequality keep zero distance
equal to zero. The trajectories there
are bounded because $a$ is bounded, both moment gradients are bounded
by differentiating under the expectation, and $-\lambda w$ damps $w$.
Oddness gives the reflected region.

Inside \eqref{eq:finite-cone}, lower bounds on $a$ and $x$ suffice to
bound the risk improvement from below. Indeed, away from the vertex
$k_i/\sqrt q\ge\sqrt3/2$ and $S\le(\pi/2)q/(1+q)$, so
$aS/(2C)\le 2.15\pi/(8\sqrt3)<1/2$.
Averaging $k_i$ over the sources gives $x$, and hence
\begin{equation}
 \Delta R\ge a\bar C/2\ge\frac{2ax}{\sqrt{1+1.75x^2}} .
 \label{eq:finite-risk}
\end{equation}

\subsection{Return of the slow run and entry of the fast run}
\label{app:finite-entry}

The two terms in the minimum bounding $\varepsilon$ in Table~\ref{tab:conditions} serve different
purposes. The one depending on $\lambda-\nus$ keeps the slow run small for
all time. The fixed upper bound lets us follow the fast run until it enters
the cone.

\paragraph{The slow run.}
Put $\omega_-=\lambda-\nus$. Under the trial bound
$\|\theta(t)\|\le1.5\Gamma\varepsilon e^{-\omega_- t}$, variation of constants
with \eqref{eq:finite-propagator} bounds the nonlinear correction relative
to $\Gamma\varepsilon e^{-\omega_- t}$ by
\[
 40(1.5\Gamma)^3\varepsilon^2\int_0^t e^{-2\omega_- s}\,\mathrm{d}s
 \le\frac{40(1.5\Gamma)^3\varepsilon^2}{2\omega_-}<\frac12 .
\]
Indeed, $40(1.5\Gamma)^3<1300$ and $\varepsilon^2\le \omega_-/1300$.
Thus the trial bound improves strictly and holds for all time, since it
starts strictly above $\varepsilon$ and stays below $.1$.
On the ball of radius $r_{\rm in}=\sqrt{\omega/80}$ the common continuation
satisfies $\tfrac12(\|\theta\|^2)'\le-\omega\|\theta\|^2+40\|\theta\|^4
\le-\omega\|\theta\|^2/2$.
As $\omega_-<\omega$ and $80(1.5\Gamma)^2<1300$, the entire slow run lies
in this ball. Every finite switch therefore gives return to zero from
every initial direction.

\paragraph{The fast run.}
Suppose $v^\top\xi>.30$ and $\varepsilon\le10^{-4}$. By time $4$ the
contracting part of the linear solution is small compared with the growing
part. Up to that time the linear solution has norm at most
$\Gamma e^{4\rho}\varepsilon<2.16\varepsilon$.
Under the trial bound $4\varepsilon$ the nonlinear correction is at most
$4\Gamma e^{4\rho}40(4\varepsilon)^3<.00023\varepsilon$,
so the trial bound holds. At time $4$ the contracting part has norm at most
$e^{-4(3.18)}\varepsilon/(1-.143^2)<.000004\varepsilon$.
Since $\|z_L(0)-v\|=\sqrt{1-e_{L,1}(0)}<.103$, the initial coefficient
along $z_R(0)$ is $\varepsilon z_L(0)^\top\xi/(z_L(0)^\top z_R(0))
>\varepsilon(.30-.103)$. By \eqref{eq:finite-phase}, the linear leading
coefficient $s_4$ at time $4$ and the total error $y_4$ satisfy
\begin{equation}
 \theta(4)=s_4 z_R(4)+y_4,\qquad
 s_4>\varepsilon(.30-.103)e^{4\rho-.016}>.193\varepsilon e^{4\rho},
 \qquad |y_4|<.00024\varepsilon .
 \label{eq:finite-entry}
\end{equation}
With $e_{R,1}>.989$ and $|e_{R,2}|<.143$, this entire error ball has
$a>0$, $x>2|p|$ and $a<2.6x$. Also $a\le4\varepsilon<2.15$.
Thus the fast run enters \eqref{eq:finite-cone}.
Oddness covers the other cap. The projection $v^\top\xi$ of a uniform
point on $\Sph^2$ is uniform on $[-1,1]$, giving the two caps total
probability $.70$.

\subsection{Growth inside the cone and a lower bound after the switch}
\label{app:finite-growth}

We work on the positive branch. The cone still contains weights arbitrarily
close to zero. To bound the
distance from zero, we measure the growing component using the left
eigenvector and subtract a penalty for deviation from the right eigenvector.
Define
\[
 Y=w-ae_R,\qquad H=a+e_L\cdot w-\eta_H|Y|,\qquad \eta_H=.18 .
\]
The linear flow contracts the deviation, so the penalty contributes
positively to the derivative of $H$. Indeed,
\begin{align*}
 (a+e_L\cdot w)'&=(\nu_L-\lambda)(a+e_L\cdot w)+N_a+e_L\cdot N_w,\\
 Y'&=-(\lambda I+e_R\beta^\top)Y+N_w-e_R N_a .
\end{align*}
The largest eigenvalue of $-(e_R\beta^\top+\beta e_R^\top)/2$
is $(M-\nu_R)/2$. It follows that
\begin{equation}
 \begin{aligned}
 H'-(\nu_L-\lambda)H&\ge\eta_H[\nu_L-(M-\nu_R)/2]|Y|+\mathcal L(w),\\
 \mathcal L(w)&=N_a+e_L\cdot N_w-\eta_H|N_w-e_R N_a| .
 \end{aligned}
 \label{eq:finite-drift}
\end{equation}
This holds almost everywhere, with the same lower bound for the right
derivative at $Y=0$. For the common continuation use
$e_R=e_L=e=(1,0)$, $\beta=4e$, $M=4$ and the mixture remainder $\bar N$.
Use the smaller penalty $\eta_{\rm m}=.10$, giving
$H_{\rm m}=a+x-.10|w-ae|$. We denote the resulting expression for
$\mathcal L$ by $\mathcal L_{\rm m}$.

For $0<H\le.205$ we will show that $H$ grows faster than the linear
factor with instantaneous rate $\nu_L-\lambda$. We then account for
oscillations within a period and show that the continuation preserves
$H_{\rm m}\ge.1925$.

\paragraph{Cost of moving away from the leading direction.}
We first estimate the error in replacing $\mathcal L(w)$ by
$\mathcal L(ae_R)$ at fixed $a$ and phase. In the cone,
$|Y|\le a+\sqrt{1.25}x$ gives $H\ge.82a+.715x$.
For $a/2.6\le x\le a$, bounding
$(x/a-e_{R,1})^2+(x/(2a)+.145)^2$ at the two endpoints in $x/a$
gives $|Y|\le.73a$ for $a>0$. For $x\ge a$, summing coordinate bounds gives
$|Y|\le1.5x-(.989-.145)a$. Hence
\begin{equation}
 H\ge
 \begin{cases}
 .868a+.916x & x\le a,\\
 1.15a+.646x & x\ge a,
 \end{cases}
 \qquad
 H_{\rm m}\ge
 \begin{cases}
 .927a+x & x\le a,\\
 .9a+.888x & x\ge a .
 \end{cases}
 \label{eq:finite-geometry}
\end{equation}
The mixture bounds use the same estimates with $e_R=e$.
Thus $H\le.205$ implies $a<.169$, $x<.287$, while
$H_{\rm m}\le.1925$ gives $a<.147$, $x<.287$.
Along the segment from $w$ to $ae_R$ (to $ae$ for the mixture),
$0\le k_i\le.36$ and $|p|\le.145$.

On these segments \eqref{eq:finite-derivative} gives
$C_\parallel'<4.37$. Differentiating $\tau_x=\zeta k_i$ and using
$|\partial_p\zeta|\le.75|p|$, $|\partial_p^2\zeta|\le.75$ gives
$\|\nabla\tau_x\|<1.16$ and $\|D^2\tau_x\|\le1.68|p|+.75k_i$. Thus
\begin{align*}
 \|D^2 C\|&\le11.4k_i+7.35|p|,\qquad
 \|\nabla S\|\le2\sqrt{1.25}k_i+1.5|p|,\\
 \|\nabla(C-4k_i)\|&\le
 \sqrt{1.25}(2.8k_i^2+1.5p^2)+.75(4.37)k_i|p| .
\end{align*}
In $D^2 S=2S'\Sigma_i+4S''(\Sigma_i w)(\Sigma_i w)^\top$ the two terms
have opposite signs as quadratic forms. Each has norm at most $3$ since
$|S''|\le2$ and $|\Sigma_i w|\le1.5\sqrt{.287^2+.145^2}$.
Combining these estimates in $N_w=a\nabla(C-4k_i)-a^2\nabla S/2$ and
\eqref{eq:finite-nonlinear} yields
\[
 \|D_w N_a\|+\|D_w N_w\|\le
 3.2k_i^2+1.7p^2+3.4k_i|p|+a(13.8k_i+9|p|)+1.5a^2 .
\]
The right side is convex and increasing in $(k_i,|p|)$ on the positive
quadrant. Its integral over a unit parametrization of either segment is
therefore bounded by the mean of the two endpoint bounds.
At the common endpoint $w$, use $(k_i,|p|)\le(1.25x,x/2)$ to get
$7.56x^2+21.75ax+1.5a^2$.

For the ordered phase, the other endpoint $ae_R$ gives $22a^2$ since
$(k_i,|p|)\le(1.073a,.145a)$. The segment has length $|Y|$ and the
penalty in $\mathcal L$ gives a factor $1+\eta_H=1.18$. Hence
\[
 |\mathcal L(w)-\mathcal L(ae_R)|
 \le1.18|Y|(11.75a^2+10.875ax+3.78x^2)
 \le1.18\cdot11.3|Y|H^2 .
\]
In \eqref{eq:finite-drift} the contraction of $Y$ contributes a positive
multiple of $|Y|$. Subtracting the error just found leaves the coefficient
of $|Y|$ in \eqref{eq:finite-outward}. Indeed, for $H\le.205$,
\[
 \eta_H[\nu_L-(M-\nu_R)/2]-1.18\cdot11.3H^2
 \ge .18[3.66-(\sqrt{20}-3.66)/2]-1.18\cdot11.3(.205)^2>.023 .
\]

For the continuation, the other endpoint $ae$ gives $18.5a^2$ for both
sources and the factor is $1+\eta_{\rm m}=1.10$. We will use this error
bound at the boundary $H_{\rm m}=.1925$,
\[
 |\mathcal L_{\rm m}(w)-\mathcal L_{\rm m}(ae)|
 \le1.10|w-ae|(10a^2+10.875ax+3.78x^2)
 \le1.10\cdot8.7|w-ae|H_{\rm m}^2 .
\]
To verify the comparisons with $11.3H^2$ and $8.7H_{\rm m}^2$, square the lower bounds in
\eqref{eq:finite-geometry}, substitute $x=a/2.6+s$ for $x\le a$ or
$x=a+s$ for $x\ge a$, and compare coefficients of $a^2,as,s^2$ for $s\ge0$.

\paragraph{Outward drift on the leading direction.}
The remaining term in \eqref{eq:finite-drift} is $\mathcal L(ae_R)$.
It supplies the cubic contribution to \eqref{eq:finite-outward}.
At $w=ae_R$, $a>0$, put $l_*=k_i/a\in[.916,1.073]$.
Here $|p|\le.145a$, $a<.169$, $\tau_x^2<.034$ and $S'(q)>.93$.
Using $\zeta^3(2.8-4.5\cdot.034)/(1+.034)>2.54$ in
\eqref{eq:finite-derivative} and integrating gives
\[
 \zeta C_\parallel'(\tau_x)-4\ge2.54k_i^2-1.5p^2,\qquad
 C_\parallel(\tau_x)-4k_i\ge.84k_i^3-1.5k_i p^2 .
\]
Since $q/(1+q)\le S\le q$, \eqref{eq:finite-nonlinear} gives
\begin{align*}
 -.25&<.84l_*^3-l_*^2-(1.5l_*+.75)(.145)^2
 \le N_a/a^3\le (2.8/3)l_*^3-.966l_*^2<.25,\\
 1.18&<2.54l_*^2-l_*-1.5(.145)^2
 \le\mathcal T/a^3\le2.8l_*^2-.93l_*<2.24 .
\end{align*}
Also $|N_w-\mathcal T\beta/4|\le.75(1.073\cdot4.10+1)\cdot.145a^3<.59a^3$.
Thus $e_L\cdot N_w\ge(.916\cdot1.18-.145\cdot.59)a^3$ and
$|N_w-e_R N_a|\le(\sqrt{1.25}\cdot2.24+.59+.25)a^3$.
Substituting these bounds into $N_a+e_L\cdot N_w-.18|N_w-e_R N_a|$
gives $\mathcal L(ae_R)\ge.12a^3$, also true at $a=0$.
Adding the contribution from contraction after subtracting the error gives
\begin{equation}
 H'-(\nu_L-\lambda)H\ge.12a^3+.023|Y|>0
 \qquad (0<H\le.205).
 \label{eq:finite-outward}
\end{equation}

\paragraph{A lower bound at every later phase.}
Take the periodic primitive $I_L'=\nu_L-\nuf$ with $\max I_L=0$.
By \eqref{eq:finite-phase}, $-.016<I_L\le0$. The phase-corrected amplitude
$\widehat H=He^{-I_L}$ satisfies $H\le\widehat H$. Thus while
$0<\widehat H\le.205$, the original amplitude $H$ lies in the range
of \eqref{eq:finite-outward}, giving $\widehat H'\ge\rho\widehat H$.
At time $4$, \eqref{eq:finite-entry} gives
\[
 \widehat H(4)\ge H(4)\ge\sqrt2(1-.143^2)s_4-1.18\sqrt2|y_4|
 >.26\varepsilon e^{4\rho},
\]
since $|Y(4)|\le\sqrt2|y_4|$. The norm bound $4\varepsilon$ also gives
$\widehat H(4)<.205$. Thus the first time after entry at which
$\widehat H=.205$ is at most
$t_++\rho^{-1}\log(.205/.26)<t_+-1$. The differential inequality
keeps $\widehat H\ge.205$ thereafter. Undoing the phase correction gives
$H=\widehat H e^{I_L}\ge.205e^{-.016}$ throughout the rest of the ordered phase.

To compare $H$ with the mixture amplitude $H_{\rm m}$ at the switch, use $|e_R-e|<.144$,
$|Y|\ge|p|-.143a$ and $H\ge.82a+.715x$. They give
\[
 H-H_{\rm m}\le.143|p|+.0144a-.08|Y|
 \le.063|p|+.02584a\le.0441H .
\]
Thus every switch after $\widehat H$ reaches $.205$ starts the continuation
with $H_{\rm m}\ge(1-.0441)\cdot.205e^{-.016}>.1925$.

\paragraph{The continuation preserves the lower bound.}
It suffices to check the boundary $H_{\rm m}=.1925$, where $a<.147$.
At the comparison point $w=ae$ the two transverse components cancel.
For $a>0$, \eqref{eq:finite-derivative} gives
\[
 \mathcal T/a^3\ge\frac{2.8-4.5(.147)^2}{1+(.147)^2}-1>1.645,
 \qquad
 N_a/a^3\ge14/15-(7.3/5)(.147)^2-1>-.099 .
\]
The second inequality integrates $C_\parallel'(\tau_x)-4\ge2.8\tau_x^2-7.3\tau_x^4$.
Since $N_a/a^3\le2.8/3$, we obtain
$\mathcal L_{\rm m}(ae)=.9\mathcal T+1.1N_a\ge1.37a^3$.
At $a=0$ both terms vanish. With $Y_{\rm m}=w-ae$, the inequality
$H_{\rm m}\le2a+|Y_{\rm m}|$ gives $8a^3\ge H_{\rm m}^3-3H_{\rm m}^2|Y_{\rm m}|$.
In the mixture version of \eqref{eq:finite-drift} the positive term
$.4|Y_{\rm m}|$ covers both errors, since
$[1.10\cdot8.7+3(1.37)/8](.1925)^2<.4$. Consequently on the boundary
\[
 H_{\rm m}'\ge H_{\rm m}[-\omega+1.37(.1925)^2/8]>0
 \qquad\text{by }\omega<40.5/80^2 .
\]

We can now convert the amplitude bounds into the guarantee from the switch
onward. After $\widehat H$ reaches $.205$, the applicable amplitude $H$ or
$H_{\rm m}$ lies between $.1925$ and $a+\sqrt{1.25}x$.
Thus $x\ge.1925/(2.6+\sqrt{1.25})>.04$.
If $a\le.04$, then $x\ge(.1925-.04)/\sqrt{1.25}>.136$. On either source
and hence on the mixture,
\[
 F_a\ge\frac{3x}{\sqrt{1+1.75x^2}}-.04(4.00633+\pi/2)>.16
\]
by $\mathcal C(\tau_i)\ge4\tau_i$ and $k_i\ge.75x$.
Within one more time unit $a\ge.04$, and the bound persists.
For every finite $T\ge t_+$, \eqref{eq:finite-risk} therefore gives
$\Delta R\ge2(.04)^2/\sqrt{1+1.75(.04)^2}>.003$ at and after the switch.

\subsection{Risk improvement at the limit}
\label{app:finite-limit}

The continuation is a bounded gradient flow of the analytic $V_\lambda$
by \eqref{eq:gaussian-kernel} and the invariant region.
It converges to a single point \citep{absil}, which is stationary since
$\dot V_\lambda=-\|\nabla V_\lambda\|^2$ and $V_\lambda$ is bounded below.
We locate this limit on the positive branch. Reversing both weights gives
the same predictor on the other branch.

\paragraph{The transverse weight decays.}
For $p>0$ write $C_\pm$ for $C$ on the sources $j=\pm1$, and set
$A_\pm=C_\parallel'(\zeta(x\pm p/2))$.
For all $\tau_x\ge0$, $(\log C_\parallel')'(\tau_x)\le3\tau_x$.
Indeed, $\mathcal D(y)\ge4(1+y/5)^{-1/2}$,
$\mathcal D'(y)\le6.8(1+y/5)^{-3/2}$ and
$3.4/(1+y/5)-2/(1+y)<3$.
Integrating gives
$(A_+-A_-)/(A_++A_-)\le\tanh(3\zeta^2xp/2)\le3\zeta^2xp/2$.
Substituting $\partial_p C_\pm=\zeta^3(\pm1/2-3px/4)A_\pm$
then yields $\partial_p\bar C\le0$.

The second moment also favors decay of $p$. Set $q_\pm=x^2+p^2\pm xp$
and $S'_\pm=S'(q_\pm)$. From $S'_-/S'_+\le(q_+/q_-)^{3/2}$ and
concavity of $\tanh$ on the positive axis,
\[
 \frac{S'_--S'_+}{S'_-+S'_+}\le
 \tanh\!\left(\tfrac32\operatorname{arctanh}\frac{xp}{x^2+p^2}\right)
 \le\frac{3xp}{2(x^2+p^2)}<\frac{2p}{x} .
\]
Since $\partial_p S(q_\pm)=(2p\pm x)S'_\pm$, we have
$\partial_p\bar S\ge0$. Thus $(p^2)'/2\le-\lambda p^2$, also for
$p\le0$ by reflection. At the limit $p=0$, \eqref{eq:finite-field} becomes
\begin{equation}
 a(x)=\frac{C_\parallel(x)}{\lambda+S(x^2)},\qquad
 f(x)=a(x)C_\parallel'(x)-a(x)^2 xS'(x^2)-\lambda x=0 .
 \label{eq:finite-axis}
\end{equation}

\paragraph{The limit has large enough output weight.}
We first exclude $0<x\le.55$ at a limit with $H_{\rm m}\ge.1925$.
In this range $q=x^2\le.3025$ and $r_a=a(x)/x$ satisfies
\begin{align*}
 C_\parallel'(x)&\ge4+q(2.8-3.77q)/(1+q),\qquad S(q)\le q-.6q^2,\\
 4+(14/15)q-1.32q^2&\le C_\parallel(x)/x\le4+(14/15)q,\\
 1-\omega/4-(1/60+.18q)q&\le r_a\le1+.234q .
\end{align*}
For the first bound use the cubic lower and quadratic upper Taylor
polynomials in the two terms of $\mathcal D$, respectively. This gives
$\mathcal D(q)\ge4+6.8q-(3.72+.13q)q^2$.
Also $S(q)\le q/\sqrt{1+2q}\le q-.6q^2$ by
$\arcsin t\le t/\sqrt{1-t^2}$ and squaring on the stated interval.
Integrate $2.8x^2-6.57x^4\le C_\parallel'(x)-4\le2.8x^2$
for the second line. For the third, subtract the denominator from
the numerator in $r_a=(C_\parallel(x)/x)/(\lambda+S)$ and use
$\lambda+S\ge4$. Since $a+x\ge H_{\rm m}$, we need $q>.009$, as
$\sqrt{.009}(2+.234\cdot.009)<.1925$.

The expression $r_a C_\parallel'-r_a^2 qS'$ increases over the allowed
range of $r_a$ since $C_\parallel'\ge4$ and $r_a\le1+.234q$.
Substituting the lower bound on $r_a$, which lies in $(0,1)$, gives
\[
 \frac{f(x)}x\ge q\left[\frac{2.8-3.77q}{1+q}-S'(q)
 -(4+2.8q)(1/60+.18q)\right]-(2+.7q)\omega .
\]
On $[.009,.03]$, $[.03,.2]$ and $[.2,.3025]$ the bracket is bounded below
by $1.51$, $.49$ and $.22$, respectively. Use the right endpoints for
the first and last terms, and bound $S'$ above by $1$, $1/1.03$ and
$1/(1.2\sqrt{1.4})$, respectively. In each interval the lower bound times
the left endpoint exceeds $(2+.7q_{\rm right})\cdot.00633$.
This gives $f(x)>0$, excluding the proposed roots.

Hence $x>.55$ and $\tau_i=x/\sqrt{1+x^2}>.48$ at the limit.
The nonnegative series for $\mathcal C$ starts with $4\tau_i+(44/15)\tau_i^3$.
By \eqref{eq:finite-axis} and $S\le(\pi/2)\tau_i^2$,
$a\ge[4\tau_i+(44/15)\tau_i^3]/[4.00633+(\pi/2)\tau_i^2]>.51$,
since this ratio increases with $\tau_i$. Stationarity in $a$ now gives
$\Delta R=(\lambda+S/2)a^2>4(.51)^2>1.04$.

\subsection{The direction criterion for a bounded delay}
\label{app:directions}

The left eigenvector measures how much of the growing linear solution is
present initially. Fix $h,\lambda$ in the positive case of
Lemma~\ref{lem:sign}, with $h$ sufficiently small, or anywhere in the
explicit range just proved. Use $z_L,z_R$ at the written start of $\wf$.
For a unit direction $\xi$ the following are equivalent.
\begin{itemize}
 \item $z_L^\top\xi\ne0$.
 \item There are $\varepsilon_0>0$ and a finite $\Delta t\ge0$ such that every
 $0<\varepsilon\le\varepsilon_0$ gives separation at every finite
 $T\ge t_++\Delta t$.
\end{itemize}
The risk bounds on the original caps carry over. The constants can be
chosen uniformly for $|z_L^\top\xi|\ge\alpha_L$ at any fixed $\alpha_L>0$.

Write $\Phi=\Phi_{\wf}$, $\mathcal P=z_R z_L^\top/(z_L^\top z_R)$
and let $\varepsilon_{\max}$ denote the initial norm bound for the caps.
Use $r_{\rm loc},C_{\rm nl},r_{\rm in}$ from \eqref{eq:basin} and choose
$\Gamma,\Gamma_\perp\ge1$, $\sigma_\perp>0$ so that
\[
 \|\Phi(t,s)\|\le\Gamma e^{\rho(t-s)},\qquad
 \|\Phi(t,0)(I-\mathcal P)\|\le\Gamma_\perp e^{-\sigma_\perp t}
 \qquad(0\le s\le t).
\]
The first bound is \eqref{eq:phase-bound}. For the second, the contraction
$1-gP/2$ per period in Appendix~\ref{app:period} gives $\sigma_\perp=g/2$.
The initial projection and final partial period have bounded norms.
For the explicit range, Appendix~\ref{app:finite-linear} gives
$\Gamma=2.1$, $\Gamma_\perp=(1-.143^2)^{-1}$ and $\sigma_\perp=3.18$.

\paragraph{Nonzero projection.}
The growing component eventually puts the fast run inside a cap at a period
boundary, where we can apply the cap guarantee with a new initial norm.
For short enough visits $v^\top z_R>\alpha$ since $z_R=v+O(P)$.
Choose $0<\eta_\perp\le1/4$ so
$(v^\top z_R-\eta_\perp)/(1+\eta_\perp)>\alpha$.
In the explicit range $v^\top z_R=(1+e_{R,1}(0))/2>(1+.989)/2$,
so $\eta_\perp=1/4$ works with $\alpha=.30$.
Take $0<\alpha_L\le|z_L^\top\xi|$ and put
\[
 t_0=P\left\lceil\frac{\log(2\Gamma_\perp/(\eta_\perp\alpha_L))}
 {(\sigma_\perp+\rho)P}\right\rceil,\qquad
 \varepsilon_0=e^{-\rho t_0}
 \min\left\{\frac{\min(\varepsilon_{\max},r_{\rm loc},1)}{2\Gamma},
 \sqrt{\frac{\eta_\perp\alpha_L\rho}{8C_{\rm nl}\Gamma^4}}\right\}.
\]
For $0<\varepsilon\le\varepsilon_0$ and $0\le t\le t_0$, the trial bound
$2\Gamma\varepsilon e^{\rho t}$ stays in the local ball.
Under this bound, integrating the cubic remainder gives
\[
 \|\theta(t)-\varepsilon\Phi(t,0)\xi\|
 \le\frac{4C_{\rm nl}\Gamma^4}{\rho}(\varepsilon e^{\rho t})^3
 \le\tfrac12\eta_\perp\alpha_L\varepsilon e^{\rho t} .
\]
The trial bound improves strictly. At $t_0$ the linear component in
$\ker z_L^\top$ is bounded by the same last quantity.
The leading component is $s_{\rm lin} z_R$ with
$|s_{\rm lin}|=\varepsilon e^{\rho t_0}|z_L^\top\xi|/(z_L^\top z_R)
\ge\alpha_L\varepsilon e^{\rho t_0}$.
Hence $\|\theta(t_0)-s_{\rm lin} z_R\|\le\eta_\perp|s_{\rm lin}|$, which yields
\[
 \frac{|v^\top\theta(t_0)|}{\|\theta(t_0)\|}>\alpha,\qquad
 (1-\eta_\perp)\alpha_L\varepsilon e^{\rho t_0}
 \le\|\theta(t_0)\|\le\min(\varepsilon_{\max},1) .
\]
The fast order starts a new period here. Its sufficient switch time
measured from the original start is at most
\[
 t_0+\rho^{-1}\log(1/\|\theta(t_0)\|)
 \le t_++\rho^{-1}\log\frac1{(1-\eta_\perp)\alpha_L}.
\]
The slow run satisfies its original bound at time zero.

\paragraph{Zero projection.}
If $z_L^\top\xi=0$, the linear solution contracts. The first contribution
that can grow comes from an $O(\varepsilon^3)$ remainder.
Set $y_3(t)=\varepsilon^3e^{\rho t}$,
$K_\perp=8\Gamma C_{\rm nl}\Gamma_\perp^3/(\rho+3\sigma_\perp)$.
As long as
\[
 \Gamma_\perp\varepsilon\le r_{\rm in}/2,\qquad
 K_\perp y_3(t)\le\min\{r_{\rm in}/2,\sqrt{\rho/(8\Gamma C_{\rm nl})}\},
\]
use the trial bound $\Gamma_\perp\varepsilon e^{-\sigma_\perp t}
+K_\perp y_3(t)$ for the norm. Cubing this sum costs at most four times
the sum of the cubes. Integrating the two contributions to the nonlinear
correction against $\Gamma C_{\rm nl}e^{\rho(t-s)}$ gives at most
\[
 \tfrac12 K_\perp y_3(t)+
 \frac{2\Gamma C_{\rm nl}K_\perp^3}{\rho}y_3(t)^3
 \le\tfrac34 K_\perp y_3(t).
\]
This improves the trial bound and keeps the state inside the return ball.
For any fixed delay $\Delta t\ge0$,
$y_3(t_++\Delta t)=\varepsilon^2e^{\rho\Delta t}\to0$.
Thus both runs return to zero at this switch for all sufficiently small
$\varepsilon$. In the two-source example the exceptional directions form
the great circle $z_L^\perp\cap\Sph^2$, of spherical measure zero.

\subsection{A common guarantee for Table~\ref{tab:clock}}
\label{app:short}

All three pairs in Table~\ref{tab:clock} have $P=1/80$, equal source
counts and $\nuf>\nus>4$ by the enclosures in Appendix~\ref{app:numerics}.
Only the linear estimates in Appendix~\ref{app:finite-linear} depend on
the specific order of visits. At this short period we can recover the
bounds needed for the nonlinear argument using balance alone.

The total upward variation of $b_\perp$ in \eqref{eq:finite-primitive} is
$2(P/2)=P$, so $\max b_\perp-\min b_\perp\le P$. That equation and time reversal
give $|e_{R,2}|,|e_{L,2}|\le P$. Thus
$4\sqrt{1-P^2}-2P\le \nu_R,\nu_L\le4+2P$, proving \eqref{eq:finite-tilt}.
Also $\nu(D)=\langle4/e_{R,1}\rangle$ gives
$0<\nu(D)-4\le4P^2/(1-P^2)<40.5/80^2$.
For either direction the phase error in \eqref{eq:finite-phase} is at most
\[
 -\tfrac12\log(1-P^2)+4P[(1-P^2)^{-1/2}-1]<.016 .
\]
This proves \eqref{eq:finite-propagator} with the same $\Gamma$.

At exact midpoint decay, $\omega_-=\rho=W/2$. The explicit bound on
$\varepsilon$ in Table~\ref{tab:conditions} becomes $\min\{10^{-4},\sqrt{W/2600}\}$, which exceeds
$10^{-12}$ in each row. Under this bound the slow run returns to zero from every
direction after every finite switch. On $\mathcal U_{.30}$ the fast run
has the risk bounds of Appendices~\ref{app:finite-growth}
and~\ref{app:finite-limit} for every finite
$T\ge t_+=2\log(1/\varepsilon)/W$.

The printed times in Table~\ref{tab:clock} also suffice. In each row,
let $T_{\rm tab}$ be the printed time and take $\varepsilon=10^{-12}$.
In table order, the lower bounds on $W$ from the interval calculation
in Appendix~\ref{app:intervals} are $2.187312555\times10^{-6}$,
$1.185483436\times10^{-11}$ and $3.38207924\times10^{-18}$. In all three rows,
\[
 \rho(t_+-T_{\rm tab}+1)
 =\log(1/\varepsilon)-\tfrac W2(T_{\rm tab}-1)
 <1.51\times10^{-5}\ll\log(.26/.205).
\]
Thus $\widehat H$ reaches $.205$ at least one time unit before
$T_{\rm tab}$ by Appendix~\ref{app:finite-growth}. This leaves the full
time needed for $a$ to reach $.04$ on the positive branch. Reflection
gives the same risk bounds on the other cap.
\section{Numerical checks}\label{app:numerics}

\subsection{Integer and interval checks for Table~\ref{tab:clock}}\label{app:intervals}

In each row the two words have the same multiset of circular stretch lengths for each source when identical labels across the period boundary are grouped together. No substring of the first word repeated twice equals the second word, its reversal or a relabeling of either.

For a string $u$ of length $\ell$, let $A_u$ be $\ell!$ times the volume of increasing visit times with labels $u$, in units of visits. Start from $A_{\emptyset}=1$ and all other entries zero. Appending $m$ letters $i$ adds
\[
 \sum_{u=xi^j,\ j\ge1}\binom{\ell}{j}m^j A_x
\]
to $A_u$. Indeed, the last $j$ times in the appended stretch occupy volume $m^j/j!$. Updating in descending degree keeps this an integer calculation. To relate the check to ordinary counts, group times falling within the same letter position. Each group of size $j$ contributes $1/j!$ and must have constant label. Distinct positions give $N_u$ and every other grouping gives a multiple of a shorter count. Thus equality of the volumes through any length is equivalent to equality of counts through that length. The first unequal coordinates for $r=2,4,6$ were $001,00001,0000001$, respectively.

The smallest decay interval width is too small to resolve by subtracting two rates near four in ordinary double precision. We used 192-bit ball arithmetic in Arb \citep{arb} with exact rational $h=1/(80L)$ and two representations of the linear flow. Write $B_1=\left(\begin{smallmatrix}0&1\\1&0\end{smallmatrix}\right)$, $B_3=\diag(1,-1)$, $M=\sqrt{20}$. Represent $(a,w)$ by $X'=aI+w_1 B_3+w_2 B_1$. One visit sends $X'$ to $U_i^{(2)} X'(U_i^{(2)})^\top$, where
\[
 U_i^{(2)}=\cosh(Mh/2)I+\frac{\sinh(Mh/2)}{M}\big(4 B_3+(4i-2)B_1\big).
\]
Differentiation gives \eqref{eq:linearization} since $B_1 B_3+B_3 B_1=0$ and both squares are $I$. The product $U^{(2)}(D)=U_{i_L}^{(2)}\cdots U_{i_1}^{(2)}$ has determinant one and we checked $\operatorname{tr}U^{(2)}(D)>2$. Its eigenvalues $e^{\pm\omega_U}$ give multipliers $e^{2\omega_U},1,e^{-2\omega_U}$ on symmetric matrices, by taking symmetric products of eigenvectors.

The second representation uses $J_i^3=M^2 J_i$ to form each factor of $G_D$ as
$I+\sinh(Mh)J_i/M+(\cosh(Mh)-1)J_i^2/M^2$. We intersected the enclosures from
\[
 \nu(D)=\frac2P\operatorname{arcosh}\frac{\operatorname{tr}U^{(2)}(D)}{2}
        =\frac1P\operatorname{arcosh}\frac{\operatorname{tr}G_D-1}{2}.
\]
The intervals give $4<\nus<\nuf$ in every row. At midpoint decay we used $t_+=2\log(1/\varepsilon)/W$. The sufficient upper bounds on $\varepsilon$ from Appendix~\ref{app:short} are approximately $2.900\times10^{-5},6.752\times10^{-8},3.607\times10^{-11}$ from the first row to the last.

\paragraph{Matching depth does not rank pairs by $W$.}
Using the same blocks, $ABABZ$ and $AABBZ$ have the same multiset of circular stretch lengths for each source as the words in \eqref{eq:running-orders}. Each contains twenty letters of each kind, but their $N_{01}$ are $254$ and $268$. They pass the symmetry checks above. Their leading coefficient for $W$ from \eqref{eq:variance} is $266/25$, smaller than $112/5$ for the pair matching through length two. At the common $h=1/3200$ their $W$ lies in $[1.038984314534,1.038984314535]\times10^{-6}$, below the first row of Table~\ref{tab:clock}.

\subsection{Trajectories for the two teachers}\label{app:trajectories}

Figure~\ref{fig:teachers} uses the Gaussian moments of Appendix~\ref{app:moments} for the loss slice and the population fields. Direct evaluation of the period products gives rates of approximately $4.002598523717057$ and $4.0056649940638005$. The difference is approximately $0.00306647$. We used $\lambda=4.004131758890429$ and the unit direction
\[
 z_R\simeq(0.707106781187,0.705981926633,0.039868775594)^\top .
\]
The sufficient time is $t_+\simeq6007.128281384672$. Period $12015$ ends at the switch. During the ordered phase we used the classical Runge--Kutta method (RK4) with $32$ steps per visit. Compared with $16$ steps the largest absolute change among the checked state components was $9.069\times10^{-8}$. We integrated the common continuation by the Radau method to $t=12695.5$. These are floating-point checks. The largest final penalized gradient norm was $1.166\times10^{-14}$.

\begin{center}
\begin{tabular}{@{}llrrrr@{}}
\toprule
Teacher & Order & $\|\theta(T)\|$ & $\Delta R(T)$ & Final norm & Final risk\\
\midrule
Original teacher & Fast & $1.1140981$ & $2.51796828$ & $1.10574112$ & $68.7538778781$\\
Original teacher & Slow & $9.99037119\times10^{-9}$ & $1.99380399\times10^{-16}$ & $9.963\times10^{-21}$ & $71.2407429515$\\
Control teacher & Fast & $0.0265109548$ & $0.00140315945$ & $2.260\times10^{-14}$ & $8.37758040957$\\
\bottomrule
\end{tabular}
\end{center}

We evaluated $\Delta R$ directly as $\E[f_*f_\theta]-\E[f_\theta^2]/2$ to avoid subtracting nearly equal risks. The baseline risks for the original teacher and control teacher are $71.2407429515$ and $8\pi/3$, respectively. For the original teacher the fast run's final improvement agreed with a separate integration to six decimal places.

\subsection{The discrete comparison and the sampling intervals}\label{app:sampling}

Each visit in Figure~\ref{fig:batch} takes eight steps of size $\eta=h/8$ with fresh minibatches. Our control, \emph{population Euler}, uses the same steps and decay with each batch gradient replaced by its population mean.

Each order has an Euler stability threshold near $\gamma$ at which the period product of $I+\eta(J_i-\lambda I)$ has spectral radius one. Eight steps per visit is the smallest power of two for which both stability thresholds exceed four. At $\eta=1/640$ the thresholds are approximately $4.001053875612$ and $4.004146577652$. Both phases use the \emph{Euler midpoint} $\lambda=4.002600226632128$ between these thresholds, below the continuous midpoint $4.004131758890429$ of Figure~\ref{fig:teachers}.

Since decay enters each step additively, we evaluate the fast product's log spectral radius at this midpoint. Dividing by $P$ gives the net Euler rate $0.001546327457$. Set $t_{\rm E}=\log(1/\varepsilon)/(\text{net Euler rate})\simeq5956.267756$. We switch at the first period ends at or after $t_{\rm E}$ and $2t_{\rm E}$. Period $11913$ ends at $5956.5$ and period $23826$ at $11913$. Both continuations use population gradient flow at the Euler midpoint.

Of $512$ independent uniform directions on the sphere, $358$ lie in the caps. We use the same directions across batch sizes. To measure sensitivity to sampling, we use $8$ or $32$ paired replicates per direction at each batch size. Each replicate compares the fast and slow orders from the same initial weights, with the same batch size and replicate index. For each run we start the two continuations from different points on the same ordered trajectory.

For each sample in a fresh batch, draw independent standard normals $X_1,Z'$ and set $X=(X_1,(2i-1)X_1/2+\sqrt{3}Z'/2)$ on source $i$. The shared-noise runs transform the same Gaussian draws using their respective source labels. With independent noise each run draws its own normals. The independent-noise group used eight pairs per direction at batch sizes $4$, $32$, $40$, $64$, $192$ and $512$.

Before each step, compute $s_X=w^\top X$ and the residual $e_X=f_*(X)-a\sigma(s_X)$ for every sample. Update $\theta$ by $\eta$ times
\[
 \operatorname{batch\ mean}\big(e_X\sigma(s_X),\ e_X a e^{-s_X^2/2}X\big)-\lambda\theta .
\]

We integrated the continuation field by the Radau method and checked convergence every $100$ time units. The numerical separation test requires the slow run to end near zero (the zero endpoint test) and the fast run to meet the convergence checks below (the nonzero endpoint test). With a linearly stable zero, a norm below $10^{-11}$ passes the zero endpoint test.

The nonzero endpoint test requires a norm above $10^{-3}$, a penalized gradient norm below $10^{-10}$ and displacement below $10^{-9}$ over the last check interval. A trajectory lingering near a saddle can pass the gradient and displacement checks, so we also require a risk improvement of at least $1.04$. Every endpoint passed one of the two endpoint tests.

Outside the caps, the numerical separation test under population Euler passed for $132/154$ directions at the earlier switch and $154/154$ at the later switch.

The table reports the shared-noise paired replicates inside the caps. At batch size four the same paired replicate passed the numerical separation test at both switches. Both runs passed the nonzero endpoint test in another replicate at that size and in one at size forty. Separate scalar code replayed the ordered phase of these three pairs, the four pairs that failed at batch size $192$ after the later switch and four independent-noise pairs with the same kinds of outcome. The original continuation and classification routines reproduced every outcome at both switches.

For Figure~\ref{fig:batch}, compute the fraction passing the numerical separation test for each direction, then average over directions inside the caps. At each batch size every direction has the same number of paired replicates. The separation rate therefore equals the pooled fraction in the corresponding count column.

Replicates for a given direction share an initial state and can have correlated outcomes. To preserve this dependence, resample the $358$ directions with replacement, retaining each direction's replicates together. Use the same resampled directions for both switches, all batch sizes and both noise schemes. For the difference intervals, subtract the shared-noise rate based on all its replicates from the independent-noise rate in each resample. The rate columns below give estimates and intervals in percent. The intervals use the $2.5$ and $97.5$ percentiles of $10000$ resamples. They are pointwise. If the observed indicators are constant, the interval collapses even though a rare outcome could be absent from the sample.

\begin{center}
\begin{tabular}{@{}rrrrrr@{}}
\toprule
Batch size & \shortstack[r]{Paired replicates\\per direction} & Earlier count & Earlier rate (\%) & Later count & Later rate (\%)\\
\midrule
$1$ & $8$ & $0/2864$ & $0\;[0, 0]$ & $0/2864$ & $0\;[0, 0]$\\
$4$ & $8$ & $1/2864$ & $0.035\;[0, 0.105]$ & $1/2864$ & $0.035\;[0, 0.105]$\\
$8$ & $8$ & $5/2864$ & $0.175\;[0.035, 0.349]$ & $5/2864$ & $0.175\;[0.035, 0.349]$\\
$16$ & $8$ & $33/2864$ & $1.15\;[0.768, 1.57]$ & $37/2864$ & $1.29\;[0.873, 1.75]$\\
$24$ & $32$ & $333/11456$ & $2.91\;[2.58, 3.24]$ & $520/11456$ & $4.54\;[4.16, 4.92]$\\
$32$ & $32$ & $767/11456$ & $6.70\;[6.24, 7.16]$ & $1499/11456$ & $13.08\;[12.47, 13.73]$\\
$40$ & $32$ & $1116/11456$ & $9.74\;[9.14, 10.35]$ & $2821/11456$ & $24.62\;[23.75, 25.50]$\\
$48$ & $32$ & $1716/11456$ & $14.98\;[14.28, 15.69]$ & $4562/11456$ & $39.82\;[38.86, 40.77]$\\
$64$ & $32$ & $2600/11456$ & $22.70\;[21.89, 23.53]$ & $7304/11456$ & $63.76\;[62.89, 64.63]$\\
$96$ & $8$ & $1109/2864$ & $38.72\;[36.80, 40.61]$ & $2597/2864$ & $90.68\;[89.63, 91.72]$\\
$128$ & $8$ & $1468/2864$ & $51.26\;[49.37, 53.18]$ & $2794/2864$ & $97.56\;[96.96, 98.11]$\\
$192$ & $8$ & $1930/2864$ & $67.39\;[65.47, 69.34]$ & $2860/2864$ & $99.860\;[99.721, 99.965]$\\
$256$ & $8$ & $2213/2864$ & $77.27\;[75.49, 79.05]$ & $2864/2864$ & $100\;[100, 100]$\\
$384$ & $8$ & $2537/2864$ & $88.58\;[87.12, 89.98]$ & $2864/2864$ & $100\;[100, 100]$\\
$512$ & $8$ & $2698/2864$ & $94.20\;[93.26, 95.15]$ & $2864/2864$ & $100\;[100, 100]$\\
\bottomrule
\end{tabular}
\end{center}

\paragraph{Growth near zero under sampling.}
Near zero, a batch of size $B_{\rm batch}$ replaces $\beta_i$ in $J_i$ by the sample mean $\hat\beta_i=B_{\rm batch}^{-1}\sum_{j=1}^{B_{\rm batch}}f_*(X^{(j)})X^{(j)}$. Projecting one linear step from $v$ back onto $v$ gives the multiplier $1+\eta(\hat\beta_{i,1}-\lambda)$. In this scalar approximation, the second-order expansion of the expected log growth gives a drop of $\eta\operatorname{Var}(f_*(X)X_1)/(2B_{\rm batch})$ per unit time relative to the population step. The two sources give $f_*(X)X_1$ the same distribution, since $f_*$ depends only on $X_1$, which is standard normal under both. Gauss--Hermite quadrature gives $\operatorname{Var}(f_*(X)X_1)=78.32719$. Equating the estimated drop to the fast order's net Euler rate gives $B_{\rm batch}\approx39.57$.

For each order, the reference rate is the log spectral radius of its population Euler period map divided by $P$. To estimate the growth rate near zero directly, each independent linear simulation iterates the sampled linear steps of one order and renormalizes once per period. It discards $256$ periods and then records two blocks of $8192$ periods. We subtract the control variate $\sum\eta(\hat\beta_{i,1}-4)$, whose mean is zero, from the accumulated log growth and divide the result by the recording time. We run $24$ simulations per order at each batch size and report two-sided $95\%$ Student $t$ intervals across simulations, which reflect sampling error but not the bias of finite-time estimates. At batch size $40$ the fast order's first interval contained zero. For that batch size we use only $256$ new simulations per order. Both orders' measured drops below their reference rates were within $4\%$ of the scalar estimate at all $15$ tested batch sizes. The fast order's estimated growth rate was negative at the six sizes through $32$ and positive at the nine from $40$ on. At batch size $32$ it was $-3.79\times10^{-4}$ ($95\%$ interval $[-3.87,-3.72]\times10^{-4}$). At batch size $40$ it was $5.50\times10^{-6}$ ($95\%$ interval $[3.69,7.31]\times10^{-6}$). The sign does not decide each pair. At batch size $32$ the estimated rate was negative, yet $1499$ of $11456$ pairs in Figure~\ref{fig:batch} passed the numerical separation test at the later switch.
\section{Independent word draws at fixed source counts}
\label{app:random}

With a fresh word each period, the long-run growth rate is a Lyapunov exponent. Let $D_1,D_2,\ldots$ be independent words with common law $\mu$. Every word has length $L$ and uses source $i$ exactly $L\pi_i$ times. Compare two such laws $\mu,\mu'$ with the same source counts, symmetric $J_i$ and a simple largest eigenvalue $\gamma$ of $\bar J$. Keep the laws, words and matrices fixed as $h\downarrow0$.

Write $\chi_h(\mu)$ for the long-run growth rate per unit time without decay. The limit in \eqref{eq:kingman} equals $\chi_h(\mu)$ for almost every sequence of draws. For $n\ge1$, the two sharp bounds are
\begin{equation}
 \label{eq:random-powers}
 |\chi_h(\mu)-\chi_h(\mu')|=
 \begin{cases}
 O(h^{\gap}) & \text{if the joint laws of } (N_u(D))_{|u|\le n}\text{ agree},\\
 O(h^{\max(2,n)}) & \text{if } \E_\mu N_u(D)=\E_{\mu'}N_u(D)\text{ for } |u|\le n .
 \end{cases}
\end{equation}
The difference at odd $n\ge3$ comes from products of counts. For example, the second moment of the pair term can still differ when all the mean counts through length three agree.

\subsection{Measuring growth along the leading direction}
\label{app:random-growth}

Put $G_{1:N}=G_{D_N}\cdots G_{D_1}$. The log norms are subadditive under the ergodic shift of the word sequence. The one-period maps and their inverses have bounded norms for fixed $h$ because there are finitely many words. Kingman's subadditive ergodic theorem \citep{Kingman1973Subadditive} gives a deterministic value
\begin{equation}
 \label{eq:kingman}
 \chi_h(\mu)=\lim_{N\to\infty}\frac{\log\|G_{1:N}\|}{NP}
  =\inf_{N\ge1}\frac{\E_\mu\log\|G_{1:N}\|}{NP}
 \quad \text{almost surely}.
\end{equation}
Partial periods and their inverses are bounded too, so the continuous-time limit is the same. Weight decay multiplies each period map by $e^{-\lambda P}$ and subtracts $\lambda$ from this rate.

For short visits the scalar $v^\top G_{1:N}v$ records the same growth. To prove this, represent a line near $v$ by $v+\upsilon$ with $\upsilon\perp v$. With $P_\perp=I-vv^\top$, the multiplier along $v$ and the new transverse coordinate are
\[
 m_D(\upsilon)=v^\top G_D(v+\upsilon),\qquad
 \Psi_D(\upsilon)=\frac{P_\perp G_D(v+\upsilon)}{m_D(\upsilon)} .
\]
On a fixed ball about zero in $v^\perp$, we have $m_D=1+P\gamma+O(P^2)>0$. Since $v^\top\bar J P_\perp=0$, differentiating the quotient gives
\[
 \Psi_D(0)=O(P^2),\qquad
 \mathrm{D}\Psi_D(\upsilon)=I+P(\bar J|_{v^\perp}-\gamma I)+O(P^2).
\]
With $g$ as in Appendix~\ref{app:growth-bound}, this derivative has norm at most $1-gP/2$ for small $P$. Thus all the maps preserve a ball of radius $CP$, taking $C$ large enough that $\|\Psi_D(0)\|\le CgP^2/2$. The transpose maps have the same estimates.

Start at $\upsilon_0=0$ and set $\upsilon_{j+1}=\Psi_{D_{j+1}}(\upsilon_j)$, $\zeta_j=v+\upsilon_j$. Use $\zeta_j$ followed by a fixed orthonormal basis of $v^\perp$ as the basis at step $j$. These bases and their inverses are uniformly bounded. From step $j$ to $j+1$, the matrix $G_D/m_D(\upsilon_j)$ for $D=D_{j+1}$ has the form
\[
 \begin{pmatrix}
  1 & v^\top G_D|_{v^\perp}/m_D(\upsilon_j)\\
  0 & \mathrm{D}\Psi_D(\upsilon_j)
 \end{pmatrix}.
\]
Indeed the first column maps to $\zeta_{j+1}$, and subtracting the component along $\zeta_{j+1}$ from each remaining column gives the quotient derivative. The upper row off the diagonal is $O(P^2)$. In the product its norm is bounded by $CP^2\sum_{j\ge0}(1-gP/2)^j$, while the first diagonal entry stays one. Consequently, uniformly over sequences and $N$,
\begin{equation}
 \label{eq:random-scalar}
 \log\|G_{1:N}\|=\log(v^\top G_{1:N}v)+O(1)
  =\sum_{j=0}^{N-1}\log m_{D_{j+1}}(\upsilon_j)+O(1).
\end{equation}
By \eqref{eq:pair-matrix}, $v^\top G_Dv=e^{P\gamma}+O(P^3)$. The transverse contribution to $m_D$ is $O(P^2)\|\upsilon_j\|=O(P^3)$. Dividing \eqref{eq:random-scalar} by $NP$ and taking the limit gives $\chi_h(\mu)=\gamma+O(h^2)$.

\subsection{Comparing laws one period at a time}
\label{app:random-comparison}

Suppose the mean counts agree through length $n$. They also fix the expectation of any product $\prod_k N_{u^{(k)}}$ with $\sum_k|u^{(k)}|\le n$. Indeed, sort the union of the selected positions and record which occurrences use each position. Each compatible pattern contributes the count of one merged word of length at most $\sum_k |u^{(k)}|$. Summing over these patterns proves the claim, including overlaps.

Write $\Delta\E=\E_\mu-\E_{\mu'}$ and set $b_j(D)=[t^j]\log(v^\top G_D(t)v)$. We will show that
\begin{equation}
 \label{eq:random-replacement}
 \chi_h(\mu)-\chi_h(\mu')=\frac{h^n}{L}\Delta\E\,b_{n+1}(D)+O(h^{n+1}).
\end{equation}
Replace the laws in $\E\log(v^\top G_{1:N}v)$ from $\mu'$ to $\mu$, one period at a time. At the position being changed, normalize the incoming column $\zeta$ and outgoing row $\ell$ by $v^\top \zeta=\ell v=1$. Forward iteration and backward iteration of the transposes give $\zeta=v+O(h)$ and $\ell=v^\top+O(h)$ by Appendix~\ref{app:random-growth}. These bounds are uniform in $N$ and the position. Both vectors are independent of the word being replaced. Conditional on the other words, the change in expectation is $\Delta\E f_D(h)$, where
\[
 f_D(t)=\log\frac{\ell G_D(t)\zeta}{\ell\zeta}.
\]
The removed factors cancel. To extract coefficients in $t$, hold $h$ and all other words fixed. Thus $\ell$ and $\zeta$ stay fixed at their values for visit duration $h$. Only the selected factor $G_D(t)$ varies. These logarithms are analytic on a common disk around zero since $\ell\zeta$ is bounded away from zero and the word set is finite.

By \eqref{eq:count-product} and the logarithm series, the coefficient of $t^j$ in $f_D$ uses only products of counts of total length at most $j$. The terms through $n$ therefore cancel in expectation. The next coefficient is smooth in $\ell,\zeta$, so evaluating it at $v^\top,v$ costs $O(h)$. Setting $t=h$ now gives
$h^{n+1}\Delta\E b_{n+1}+O(h^{n+2})$ per replacement. The remainder bound is uniform in the replacement position and in $N$. Thus the sum of the errors is $O(Nh^{n+2})$, which after division by $NP=NLh$ gives the $O(h^{n+1})$ remainder in \eqref{eq:random-replacement}.

The one-period norm and inverse norm bounds give a uniform bound on the normalized log norms, so their expectations converge as well. Equations~\eqref{eq:random-scalar} and \eqref{eq:kingman} now give \eqref{eq:random-replacement} as $N\to\infty$.

For $n=1$, \eqref{eq:pair-matrix} gives $b_2=0$. This proves the mean-count bound in \eqref{eq:random-powers}. For the joint-law bound only odd $n$ need further work. Set $m=n+1$, which is even. Taking degree $m$ in \eqref{eq:transpose-growth} gives
\[
 2v^\top G_{D,m}v=-\sum_{j=1}^{m-1}(-1)^j v^\top G_{D,j}^\top G_{D,m-j}v .
\]
Every other term of $b_m$ already uses only coefficients of degrees below $m$. Thus $b_m$ is a function of the counts through $n$ and joint matching cancels its expectation difference. This gives the extra power.
For example, at $m=4$ the identity gives $v^\top G_{D,4}v=L\gamma v^\top G_{D,3}v-\|G_{D,2}v\|^2/2$. In the logarithm the term involving $G_{D,3}$ cancels, and \eqref{eq:pair-matrix} yields $b_4=-L^2\|K_Dv\|^2/2$.

\subsection{Examples attaining both powers}
\label{app:random-sharp}

Both powers are attained with the two sources of Section~\ref{sec:setup}. For joint matching, first take point masses on the orders in Appendix~\ref{app:counting}. The long-run growth rates then equal the periodic rates, with difference \eqref{eq:sharp-coefficient}. To make both laws nonconstant, assign the same mass $\tau_{\rm mix}\in(0,1)$ to a third balanced word of that length in each law. The count vectors still have identical distributions through $r=\gap$. Applying \eqref{eq:random-replacement} at $n=r$ multiplies the original leading coefficient by $1-\tau_{\rm mix}$. This also proves sharpness for mean matching at $n=1$ and all even $n$.

For odd $n\ge3$ we can change the dependence between two blocks while keeping all mean counts through $n$. Use the Thue--Morse words directly, without substitution. Take
\[
 U_+=p_1,\quad U_-=q_1,\qquad V_+=p_{n-2},\quad V_-=q_{n-2}.
\]
The law $\mu$ puts equal mass on $U_+V_+,U_-V_-$ and $\mu'$ on $U_+V_-,U_-V_+$. All four words are balanced. For $n=3$ the two supports are $\{0101,1010\}$ and $\{0110,1001\}$. In general the difference of the mean count polynomials factors as
\[
 \Delta\E\mathcal N_D=\tfrac12(\mathcal N_{U_+}-\mathcal N_{U_-})
                                (\mathcal N_{V_+}-\mathcal N_{V_-}).
\]
By Appendix~\ref{app:counting}, the factors start in degrees at least $2$ and $n-1$. Thus the mean counts agree through $n$.

For the matrix products use \eqref{eq:block-difference} with $U=J_0,V=J_1$. Write $\Omega_{01}=[J_1,J_0]$ and $J_\Sigma=J_0+J_1$. The two block differences are
\[
 G_{U_+}-G_{U_-}=h^2 \Omega_{01}+O(h^3),\qquad
 G_{V_+}-G_{V_-}=h^{n-1}\Delta_{n-2}+O(h^n),
 \qquad\Delta_{n-2}=2^{(n-3)(n-4)/2}\operatorname{ad}_{J_\Sigma}^{n-3}\Omega_{01} .
\]
The four choices of signs give half a mixed difference of $(Y,X)\mapsto\log(v^\top YXv)$, where $Y$ is the second block matrix. At $(I,I)$ the mixed derivative in directions $(H,K)$ is
$v^\top HKv-(v^\top Hv)(v^\top Kv)=v^\top H P_\perp Kv$.
Integrating the derivative over the two segments joining the block matrices gives
\[
 \Delta\E b_{n+1}=\tfrac12 v^\top \Delta_{n-2}P_\perp \Omega_{01} v .
\]
Indeed the derivative varies by $O(h)$ on the segments, giving an error $O(h^{n+2})$ after multiplication by the two differences.

By \eqref{eq:linearization}, $\Omega_{01} v$ is a nonzero vector along the second input coordinate. Thus $P_\perp \Omega_{01} v=\Omega_{01} v$ and $J_\Sigma \Omega_{01} v=0$, while $v^\top J_\Sigma=2\gamma v^\top$. Between $v^\top$ and $\Omega_{01} v$ each commutation with $J_\Sigma$ therefore multiplies the result by $2\gamma$. Since $v^\top \Omega_{01}^2v=-\|\Omega_{01} v\|^2$, we obtain
\[
 \Delta\E b_{n+1}=-\tfrac12\,2^{(n-3)(n-4)/2}(2\gamma)^{n-3}\|\Omega_{01} v\|^2\ne0 .
\]
Equation~\eqref{eq:random-replacement} now gives a nonzero difference at degree $n$.

\subsection{Switching after independent word draws}
\label{app:random-switch}

Use the field assumptions of Lemma~\ref{lem:sign} for the corresponding sign, in addition to the symmetric source Jacobians above. Take sufficiently short visits and fix $h,\lambda$ with
\begin{equation}
 \label{eq:random-decay}
 \max\{\gamma,\chi_h(\mu')\}<\lambda<\chi_h(\mu).
\end{equation}
The fast run draws from $\mu$ and the slow run from $\mu'$. In this interval $\lambda-\gamma=O(h^2)$ by Appendix~\ref{app:random-growth}. All estimates for a single period in Appendix~\ref{app:sign} that use only the common frequencies and field bounds apply uniformly to the finite word set.

\paragraph{Negative cubic coefficient.}
From a common small ball both runs return to zero after every finite switch, for every sequence of words. In fact Appendix~\ref{app:negative} bounds the change of squared norm over any allowed period by
$-|c|P\|\theta\|^4+O(P^2\|\theta\|^2)$. For $r_{\rm av}/4\le\|\theta\|\le r_{\rm av}/2$ the change is nonpositive. Inside $r_{\rm av}/4$ the norm grows by a factor of at most $\sqrt2$. Every partial period stays in the ball of attraction of radius $r_{\rm av}$. Induction works for any choice of the next word.

\paragraph{Positive cubic coefficient, fast run.}
Almost surely, every sufficiently small nonzero start in fixed caps about $\pm v$ gives learning after every sufficiently late finite switch. The time can depend on the sequence and the initialization. Individual periods may contract the leading coordinate, so we track the product of its multipliers.

Use the columns $\zeta_j$ of Appendix~\ref{app:random-growth} before period $j+1$. Iterating the transposed matrices backward from the future gives rows $\ell_j=v^\top+O(P)$, normalized by $\ell_j\zeta_j=1$. Indeed, starting from $v^\top$ at successively later endpoints gives a limit by the uniform contraction, and the final normalization is bounded since $\zeta_j=v+O(P)$. For $D=D_{j+1}$ and $M_D=e^{-\lambda P}G_D$,
\[
 M_D \zeta_j=\vartheta_j \zeta_{j+1},\qquad
 \ell_{j+1}M_D=\vartheta_j\ell_j,\qquad
 \vartheta_j=e^{-\lambda P}m_D(\upsilon_j)=1+P(\gamma-\lambda)+O(P^2).
\]
The row multiplier equals the column multiplier by evaluation on $\zeta_j$. By \eqref{eq:random-scalar}, almost surely
\[
 \frac1{NP}\sum_{j=0}^{N-1}\log\vartheta_j\longrightarrow\chi_h(\mu)-\lambda>0 .
\]

Decompose $\theta=s_{\mu,j}\zeta_j+y$ with $s_{\mu,j}=\ell_j\theta$, $y\in\ker\ell_j$. Since $|v^\top y|\le CP\|y\|$, the estimate in Appendix~\ref{app:period} gives $\|M_Dy\|\le(1-gP/2)\|y\|$, now with $M_Dy\in\ker\ell_{j+1}$. Projecting \eqref{eq:period-cubic} in the next basis yields, for $\|y\|\le s_{\mu,j}$ and $s_{\mu,j}>0$,
\[
 s_{\mu,j+1}=\vartheta_j s_{\mu,j}+P s_{\mu,j}^3\{c+O(P+\|y\|/s_{\mu,j}+s_{\mu,j}^2)\},\qquad
 \|y'\|\le (1-gP/2)\|y\|+C_1P s_{\mu,j}^3 .
\]
Choose $K\ge\max(1,4C_1/g)$, then a small $d>0$, then $P\le d^2$ sufficiently small. On $\|y\|\le Kd^2s_{\mu,j}$, $0<s_{\mu,j}\le d$, the braces are at least $c/2$ and $\vartheta_j\ge1-gP/8$. Hence
\[
 \|y'\|\le Kd^2(1-gP/4)s_{\mu,j}\le Kd^2s_{\mu,j+1},\qquad s_{\mu,j+1}\ge\vartheta_j s_{\mu,j} .
\]
Since $\zeta_0=v$ and $\ell_0=v^\top+O(P)$ uniformly, we can choose fixed caps about $\pm v$ that start inside the cones with $|s_{\mu,0}|\ge\varepsilon/2$. Take $\varepsilon$ small enough that $|s_{\mu,0}|<d$ and use oddness for the negative cap. Until exit, $|s_{\mu,N}|\ge |s_{\mu,0}|\prod_{j<N}\vartheta_j$. On the same probability-one event for all these starts, the product diverges. Thus exit occurs in finite time, and the bound on the last increment gives $d\le |s_{\mu,N}|\le2d$.

At exit $\theta=s_{\mu,N}v+O(d^3)$, so \eqref{eq:exit-energy} gives $E_\gamma(\theta)\le-cd^4/8$. The negative sublevel in Appendix~\ref{app:capture} is common to every word. Indeed \eqref{eq:capture-step} decreases $E_\gamma$ on the same band about its regular boundary for all words, and every partial period changes it by $O(P)$. Thus every subsequent switch gives $E_\lambda\le-\delta$ for a common $\delta>0$. The common continuation preserves $\Delta R\ge\delta$ and converges to a single point by Appendix~\ref{app:capture}.

\paragraph{Positive cubic coefficient, slow run.}
For fixed $h,\lambda$ in \eqref{eq:random-decay}, the probability of return to zero after every finite switch, simultaneously for all starts of norm at most $\varepsilon$, tends to one as $\varepsilon\downarrow0$. The radius on which we prove return depends on the word sequence.

By \eqref{eq:kingman} with decay, some finite number $m$ of periods gives $\E_{\mu'}\log\|M_{D_m}\cdots M_{D_1}\|<0$. There are finitely many such blocks. Each nonlinear block map is odd near zero with a cubic remainder after its linear part. On the ball of radius $r_0$ its amplification in norm is therefore at most
\[
 \mathcal B=\|M_{D_m}\cdots M_{D_1}\|+C_m r_0^2 .
\]
Choose $r_0>0$ small enough that $\E_{\mu'}\log\mathcal B<0$. Shrink it so every partial block stays inside the attracting ball in \eqref{eq:basin}, using continuity over the finite block duration and $\lambda>\gamma$. Disjoint blocks give independent copies $\mathcal B_j$ of this bound. The strong law implies $\mathcal A=\sup_{k\ge0}\prod_{j=1}^k \mathcal B_j<\infty$ almost surely. Starting at norm at most $r_0/\mathcal A$ keeps every block endpoint within $r_0$ by induction, hence every switch returns. The probability that $r_0/\mathcal A\ge\varepsilon$ tends to one. This conclusion and the almost-sure fast conclusion allow any coupling of the two runs with the prescribed marginal laws.
\section{The sign test at any fixed student width}
\label{app:width}

With several hidden units, the growth rate repeats across
units. The cubic term then determines how the units affect each
other. If the quartic form below is positive in even one direction,
we obtain separation on an open set of initial directions.

\subsection{The cubic field on the leading eigenspace}
\label{app:width-field}

Fix an integer $m\ge1$ and take
\[
 f_\theta(X)=\sum_{j=1}^m a_j\sigma(w_j^\top X),\qquad
 \theta=(\theta_j)_{j=1}^m,\qquad \theta_j=(a_j,w_j).
\]
Use the half squared error and the same decay on all weights.
Fix two words of length $L$ with common source frequencies.
Assume $\bar\beta\ne0$. The activation is odd with unit slope
and a third derivative at zero. The width-$m$ source risks are locally $C^6$ with locally
bounded derivatives up to the sixth that can be taken under the
expectation. Require $\E|f_*X_e^3|<\infty$ when $\sigma'''(0)\ne0$.
The full source fields are odd and $C^5$ with their first five derivatives
bounded on a common ball about zero.

The source risk has quadratic term $-\sum_j a_j\beta_i^\top w_j$,
so its field has Jacobian $J_i^{(m)}=I_m\otimes J_i$.
Exponentiation and multiplication preserve the copies. Thus
$\nu_\pm$ and $\gamma$ are the single-unit rates. The leading
eigenspace of $\bar J^{(m)}$ is the range of the isometry
$\mathcal V \mathbf{s}=(s_j v)_{j=1}^m$ for $\mathbf{s}\in\R^m$, with gap $g$
on its orthogonal complement.

On $\theta=\mathcal V \mathbf{s}$, the prediction terms of degree two and
four are $X_e\|\mathbf{s}\|^2/2$ and $\sigma'''(0)X_e^3\sum_j s_j^4/24$.
Squaring the degree-two term couples all units, whereas the teacher
contributes separately on each. With the two constants from
Appendix~\ref{app:moments}, this gives
\begin{equation}
 \begin{aligned}
 E_\lambda(\mathcal V \mathbf{s})
 &=\tfrac12(\lambda-\gamma)\|\mathbf{s}\|^2-\tfrac14 Q(\mathbf{s})+O(\|\mathbf{s}\|^6),\\
 Q(\mathbf{s})&=c_{\rm teach}\sum_j s_j^4-c_{\rm stud}\|\mathbf{s}\|^4 .
 \end{aligned}
 \label{eq:width-quartic}
\end{equation}
The negative gradient of this restriction equals
$\mathcal V^\top\bar F^\lambda(\mathcal V \mathbf{s})$. Taylor expansion
of that odd field gives the projection
\[
 -(\lambda-\gamma)\mathbf{s}+N_\parallel(\mathbf{s})+O(\|\mathbf{s}\|^5),\qquad
 N_{\parallel,j}(\mathbf{s})=c_{\rm teach}s_j^3-c_{\rm stud}\|\mathbf{s}\|^2s_j .
\]
Thus $Q(\mathbf{s})=\mathbf{s}^\top N_\parallel(\mathbf{s})$. We use this projection at points
of the eigenspace and estimate departures from it below.

\paragraph{The two strict tests.}
For sufficiently short visits and every $b<\lambda<\nuf$,
the following conclusions hold.
\begin{itemize}
\item If $Q(\mathbf{s})<0$ for all $\mathbf{s}\ne0$, both runs return to zero after
every finite switch from a fixed ball about zero.
\item If $Q(\mathbf{s})>0$ for some $\mathbf{s}$, assume also that the full source fields
are globally $C^1$ and the mixture risk is real analytic and bounded
below. There exist $k,\delta>0$ and a nonempty open set of directions
on the full parameter sphere such that, for
$0<\varepsilon\le k\sqrt{\lambda-b}$, the slow run returns to zero
after every finite switch from every direction. On the open set the
fast run learns at every finite $T\ge t_+$, with $\Delta R\ge\delta$
from the switch onward, including at the limit.
\end{itemize}
The constants and sets may depend on the width, task and words.
They are uniform in $h,\lambda,\varepsilon,T$ in the stated ranges.
Since $0<\sum_j s_j^4\le\|\mathbf{s}\|^4$ for $\mathbf{s}\ne0$ with equality in the
upper bound on a coordinate axis, the tests are equivalent to
$c_{\rm teach}<c_{\rm stud}$ and $c_{\rm teach}>c_{\rm stud}$,
respectively.

\subsection{Return for a negative quartic and control of the slow run}
\label{app:width-return}

For the negative case, let $c_0=-\max_{\|\mathbf{s}\|=1}Q(\mathbf{s})>0$.
Write $q_\theta=\|\theta\|$ and $q_\perp=\|(I-\mathcal V\mathcal V^\top)\theta\|$.
For the full cubic $\bar N_3$ the polynomial
$Q_{\rm full}(\theta)=\theta^\top\bar N_3(\theta)$ satisfies
$Q_{\rm full}(\mathcal V \mathbf{s})=Q(\mathbf{s})$. Its derivative on the ball of radius $q_\theta$
is $O(q_\theta^3)$. Hence
\[
 Q_{\rm full}(\theta)\le-c_0(q_\theta^2-q_\perp^2)^2+Cq_\theta^3q_\perp .
\]
This is the estimate used in Appendix~\ref{app:negative}. The
transverse gap absorbs the mixed term in exactly the same way,
giving \eqref{eq:negative-radial} for this projection. The proof on
the annulus there uses only this bound and local field derivatives,
so the same induction proves the first conclusion.

For the positive case, use the period coordinates of
Appendix~\ref{app:period} in each block. For a word $D$ write
\[
 \theta=\mathcal Z_D \mathbf{s}_D+y,\qquad
 \mathcal Z_D \mathbf{s}_D=(s_{j,D}z_{R,D})_{j=1}^m,\qquad
 s_{j,D}=\ell_D\theta_j,\qquad \ell_Dy_j=0 .
\]
The exact linear map multiplies every $s_{j,D}$ by $\mu_D$ and contracts
$y$ by a factor at most $1-gP/2$. The expansion
\eqref{eq:period-cubic} holds in the full space since its integral
estimate uses only bounded derivatives and the common frequencies.
Taking $\|\theta\|_*=\max\{\|\mathbf{s}_D\|,\|y\|\}$ therefore gives
\[
 \|\Pi_{\ws}(\theta)\|_*
 \le (e^{-\omega_-P}+CP\|\theta\|_*^2)\|\theta\|_* .
\]
The mixture estimate \eqref{eq:basin} also holds with the full
field's cubic bound since $\bar J^{(m)}\preceq\gamma I$.
Appendix~\ref{app:slow} now gives return from every direction
at the stated initial scale.

\subsection{Growth when one unit dominates}
\label{app:width-cone}

Suppose $c_{\rm teach}>c_{\rm stud}$. Select $0<\vartheta_{\rm c,0}<\vartheta_{\rm c}<1$ with
\[
 q_*:=c_{\rm teach}-c_{\rm stud}(1+\vartheta_{\rm c}^2)^2>0 .
\]
For a vector indexed by units let the subscript $-j$ omit entry $j$.
Write $\xi^\parallel=\mathcal V^\top\xi$. We use the open set of
unit directions satisfying
\begin{equation}
 \|\xi^\parallel\|>1/2,\qquad
 \|\xi^\parallel_{-j}\|<\vartheta_{\rm c,0}|\xi^\parallel_j|
 \quad\text{for some }j .
 \label{eq:width-directions}
\end{equation}
It contains a neighborhood of each $\pm\mathcal V e_j$ in the
parameter sphere, where $e_j$ is the $j$th coordinate vector in
$\R^m$. Permuting units and reversing both weights of a unit preserve the predictor and
commute with every flow. We can thus take $j=1$ and $\xi^\parallel_1>0$.

\paragraph{Preserving dominance.}
Write $\mathbf{s}_+$ for $\mathbf{s}_{\wf}$, with entries $s_{j,+}$. The leading coordinates grow at identical linear rates. To compare
them we need the error after projecting the cubic in \eqref{eq:period-cubic}.
For the fast order and $\|y\|\le\|\mathbf{s}_+\|$,
\begin{equation}
 \begin{aligned}
 \mathbf{s}_+'&=e^{\rho P}\mathbf{s}_++P N_\parallel(\mathbf{s}_+)+e_+,\\
 \|e_+\|&\le CP\big[(P+\|\mathbf{s}_+\|^2)\|\mathbf{s}_+\|^3+\|\mathbf{s}_+\|^2\|y\|\big],\\
 \|y'\|&\le(1-gP/2)\|y\|+CP\|\mathbf{s}_+\|^3 .
 \end{aligned}
 \label{eq:width-step}
\end{equation}
Indeed, $\mathcal Z_{\wf}=\mathcal V+O(P)$ and the projection
onto the $\mathbf{s}_+$ coordinates is $\mathcal V^\top+O(P)$. The derivative
of the full cubic between $\mathcal V \mathbf{s}_+$ and $\theta$ is
$O(\|\mathbf{s}_+\|^2)$, giving the stated cost of changing its argument.

For a small exit amplitude $d>0$ consider the cone
\[
 s_{1,+}>0,\qquad \|\mathbf{s}_{+,-1}\|\le\vartheta_{\rm c} s_{1,+},\qquad \|y\|\le Kd^2s_{1,+} .
\]
While $s_{1,+}<d$ and $Kd^2\le1$, the two error terms in
\eqref{eq:width-step} are at most $\kappa P s_{1,+}^3$ in the leading
coordinates and $C_y P s_{1,+}^3$ in the transverse coordinates,
where $\kappa=C[P+(1+K)d^2]$ with $C,C_y$ independent of $K,d$.
First take $K\ge\max\{1,2C_y/g\}$. Then choose $d<1/16$ and $P$
small enough that $Kd^2\le1$ and
\[
 \kappa<\min\left\{\frac{c_{\rm teach}-c_{\rm stud}(1+\vartheta_{\rm c}^2)}2,
             \frac{\vartheta_{\rm c} c_{\rm teach}(1-\vartheta_{\rm c}^2)}{2(1+\vartheta_{\rm c})}\right\}.
\]
The first bound gives $s_{1,+}'\ge e^{\rho P}s_{1,+}+
\tfrac12[c_{\rm teach}-c_{\rm stud}(1+\vartheta_{\rm c}^2)]Ps_{1,+}^3$,
so $\|y'\|\le Kd^2s_{1,+}'$ by the choice of $K$.

The second bound controls competition with the other leading
coordinates. Before adding $e_+$, each $s_{j,+}$ is multiplied by
$e^{\rho P}+P(c_{\rm teach}s_{j,+}^2-c_{\rm stud}\|\mathbf{s}_+\|^2)$, which
is positive for small $P$. For $j>1$ this factor is below that for
$s_{1,+}$ by at least $P c_{\rm teach}(1-\vartheta_{\rm c}^2)s_{1,+}^2$.
Using $\|\mathbf{s}_{+,-1}\|\le\vartheta_{\rm c} s_{1,+}$ and including the error gives
\[
 \vartheta_{\rm c} s_{1,+}'-\|\mathbf{s}_{+,-1}'\|
 \ge [\vartheta_{\rm c} c_{\rm teach}(1-\vartheta_{\rm c}^2)-(1+\vartheta_{\rm c})\kappa]Ps_{1,+}^3>0.
\]
Thus both cone bounds hold through the exit step.

\paragraph{Loss at exit.}
At the first period end with $s_{1,+}\ge d$, \eqref{eq:width-step}
gives $s_{1,+}\le2d$. Inside the cone $Q(\mathbf{s}_+)\ge q_* s_{1,+}^4$.
For $P\le d^2$, we have $\theta=\mathcal V \mathbf{s}_++O(d^3)$, so
the transverse quadratic loss and the change in the quartic on
replacing $\theta$ by $\mathcal V \mathbf{s}_+$ are both $O(d^6)$. As in
\eqref{eq:exit-energy},
\[
 E_\gamma(\theta)
 =\tfrac12\theta^\top(\gamma I-\bar J^{(m)})\theta
     -\tfrac14 Q_{\rm full}(\theta)+O(\|\theta\|^6)
 \le -\tfrac14 q_*s_{1,+}^4+O(d^6)\le -q_*d^4/8 .
\]
Fix $d$ small enough for this bound before choosing the time
allowed for entry into the cone.

\paragraph{Entry and switch time.}
The directions in \eqref{eq:width-directions} allow an initial
transverse component as large as $O(\varepsilon)$. We first let it
contract for a fixed time $t_0$. At period $j_0=\lceil t_0/P\rceil$
the linear solution has leading vector
$e^{\rho j_0P}\varepsilon(\xi^\parallel+O(P))$
and transverse norm at most $Ce^{-gt_0/2}\varepsilon$.
Choose $t_0$ making this at most $Kd^2\varepsilon/16$.
On $[0,t_0+P]$ the nonlinear state is $O_{t_0}(\varepsilon)$
by local Lipschitz continuity, so variation of constants bounds
its difference from the linear solution by $O_{t_0}(\varepsilon^3)$.
Since $\xi^\parallel_1>1/(2\sqrt{1+\vartheta_{\rm c,0}^2})$ and $\vartheta_{\rm c,0}<\vartheta_{\rm c}$,
the relative errors $O(P)+O_{t_0}(\varepsilon^2)$ leave both cone
bounds valid at $j_0P$ with $\varepsilon/4\le s_{1,+}<d$.
These choices are uniform since $\varepsilon\le k\sqrt{\lambda-b}$
and $\lambda-b=O(P)$.

Geometric growth now gives exit by
\[
 j_0P+\rho^{-1}\log(4d/\varepsilon)+P\le t_+ ,
\]
since $4d e^{\rho(t_0+2P)}<1$ for small $P$. The fixed negative
loss at exit lets us apply Appendix~\ref{app:capture} in the full
space, giving the risk improvement and convergence for every later
switch. For the original teacher in \eqref{eq:teachers}, Appendix~\ref{app:moments}
gives $c_{\rm teach}>c_{\rm stud}$. The Gaussian kernel
\eqref{eq:gaussian-kernel} applies to every pair of units, so the
regularity hypotheses hold at each fixed width.
Fix the matching depth and the width. For the orders of
Theorem~\ref{thm:main}, the second test of
Appendix~\ref{app:width-field} now gives separation from an open set
of initial directions.

\subsection{A numerical check at widths one to four}
\label{app:width-check}

We repeat the comparison of Figure~\ref{fig:teachers} at widths
$m=1,2,3,4$ with the same orders, $h$, decay and $\varepsilon$. For each
width we draw $512$ independent uniform directions on the unit sphere
of $\R^{3m}$ and use them for both orders, both teachers and both
switches. Both phases follow population gradient flow. We switch
at $T=6007.5$ as in Figure~\ref{fig:teachers} and at $T=9010.5$, the
period end nearest $1.5t_+$. The table counts the
directions that pass the numerical separation test of
Appendix~\ref{app:sampling} with the original teacher.

\begin{center}
\begin{tabular}{@{}lrrrr@{}}
\toprule
Width $m$ & $1$ & $2$ & $3$ & $4$\\
\midrule
Switch at $T=6007.5$ & $485$ & $506$ & $511$ & $512$\\
Switch at $T=9010.5$ & $512$ & $512$ & $512$ & $512$\\
\bottomrule
\end{tabular}
\end{center}

For every remaining direction both runs passed the zero endpoint test.
With the control teacher both runs passed it for all $512$ directions
at every width and both switches.

We integrated the ordered phase by a fifth-order Dormand--Prince method
with one step per visit and the continuation by the Radau method. For
the original teacher at $m=3$, eight directions used an eighth-order
Dormand--Prince method for the continuation instead. For $62$
combinations of teacher, width and direction we repeated both orders at
both switches with four steps per visit and tighter tolerances in the
continuation. All $248$ endpoint classifications stayed the same.
\end{document}